\documentclass[11pt,letterpaper]{article}
\usepackage[T1]{fontenc}
\usepackage{times}
\usepackage{microtype}
\usepackage[margin=0.8in,top=0.85in,bottom=0.85in,headheight=15pt,headsep=18pt]{geometry}
\usepackage{graphicx}
\usepackage{xcolor}
\definecolor{reportink}{HTML}{162F39}
\definecolor{reportmuted}{HTML}{536574}
\definecolor{fidelityteal}{HTML}{087F83}
\definecolor{fidelitypale}{HTML}{EDF7F6}
\definecolor{fidelityerror}{HTML}{A33232}
\usepackage{booktabs}
\usepackage{array}
\newcolumntype{P}[1]{>{\raggedright\arraybackslash}p{#1}}
\usepackage{amsmath,amssymb,mathtools,amsthm}
\usepackage{algorithm}
\usepackage{algorithmic}
\usepackage[round,authoryear]{natbib}
\usepackage[section]{placeins}
\usepackage{caption}
\usepackage{fancyhdr}
\usepackage{hyperref}
\hypersetup{colorlinks=true,linkcolor=fidelityteal,citecolor=fidelityteal,urlcolor=fidelityteal,pdftitle={Preserving Task Principles in Recursive Self-Play},pdfauthor={Runsheng Yu, Shuxin Zhuang, Zhuoyang Song, Yanchen Deng, Tao Li},bookmarksnumbered=true}
\renewcommand{\headrulewidth}{0pt}
\renewcommand{\footrulewidth}{0pt}
\fancypagestyle{plain}{\fancyhf{}\fancyfoot[R]{\small\sffamily\color{reportmuted}\thepage}\renewcommand{\headrulewidth}{0pt}}
\makeatletter
\renewcommand\section{\@startsection{section}{1}{\z@}{-2.5ex plus -0.6ex minus -0.3ex}{1.1ex plus 0.2ex}{\sffamily\large\bfseries\color{reportink}}}
\renewcommand\subsection{\@startsection{subsection}{2}{\z@}{-2ex plus -0.4ex minus -0.2ex}{0.8ex plus 0.2ex}{\sffamily\normalsize\bfseries\color{reportink}}}
\renewcommand\paragraph{\@startsection{paragraph}{4}{\z@}{1.3ex plus 0.2ex}{-0.7em}{\normalsize\bfseries\color{reportink}}}
\renewcommand\@seccntformat[1]{\textcolor{fidelityteal}{\csname the#1\endcsname}\hspace{0.8em}}
\makeatother
\newsavebox{\reportabstractbox}
\renewenvironment{abstract}{%
\par\vspace{0.65em}\begingroup
\setlength{\fboxsep}{10pt}\setlength{\fboxrule}{0.4pt}%
\begin{lrbox}{\reportabstractbox}\begin{minipage}{\dimexpr\linewidth-2\fboxsep-2\fboxrule\relax}
{\centering\sffamily\bfseries\color{fidelityteal}\normalsize Abstract\par}
\vspace{0.55em}\small\setlength{\parskip}{4pt}\ignorespaces
}{%
\par\end{minipage}\end{lrbox}%
\noindent\fcolorbox{fidelityteal!35}{fidelitypale!42}{\usebox{\reportabstractbox}}\par\endgroup
}

\newcommand{\std}[1]{\,{\scriptsize\textcolor{black!65}{$\pm #1$}}}
\newcommand{\tablestyle}{\small\setlength{\tabcolsep}{4pt}\renewcommand{\arraystretch}{1.16}}
\newcommand{\E}{\mathbb{E}}

\begin{document}
\thispagestyle{plain}
\noindent{\sffamily\bfseries\color{fidelityteal}\large RGSP}\hfill%
\raisebox{-0.3\height}{\includegraphics[height=24pt]{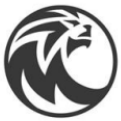}}\hspace{12pt}%
\raisebox{-0.3\height}{\includegraphics[height=20pt]{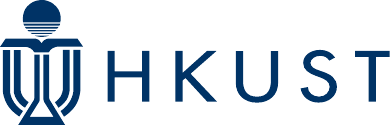}}\hspace{12pt}%
\raisebox{-0.3\height}{\includegraphics[height=22pt]{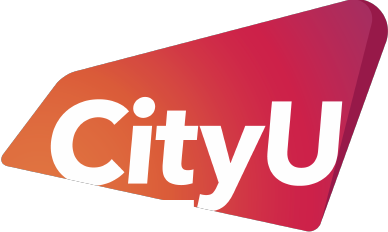}}\hspace{12pt}%
\raisebox{-0.3\height}{\includegraphics[height=24pt]{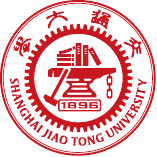}}\hspace{16pt}%
\raisebox{-0.3\height}{\includegraphics[height=22pt]{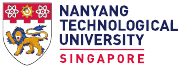}}\par
\vspace{0.5em}
{\color{fidelityteal!45}\rule{\linewidth}{0.5pt}}\par
\vspace{0.65em}
{\centering\rmfamily\mdseries\scshape\color{black}\fontsize{17}{21}\selectfont Preserving Task Principles  in Recursive Self-Play\par}
\vspace{0.7em}
{\centering\rmfamily\color{black}
{\fontsize{10.5}{13}\selectfont\bfseries
Runsheng Yu\textsuperscript{1,2}\quad
Shuxin Zhuang\textsuperscript{1,3,*}\quad
Zhuoyang Song\textsuperscript{1}\quad
Yanchen Deng\textsuperscript{4}\quad
Tao Li\textsuperscript{5}\par}
\vspace{0.3em}
{\fontsize{9}{11}\selectfont
\textsuperscript{1}Lionrock AI Lab\par
\textsuperscript{2}The Hong Kong University of Science and Technology\quad
\textsuperscript{3}City University of Hong Kong\par
\textsuperscript{4}Nanyang Technological University\quad
\textsuperscript{5}Shanghai Jiao Tong University\par}
\vspace{0.25em}
{\fontsize{8.5}{10}\selectfont
Email: \href{mailto:runshengyu@gmail.com}{\texttt{runshengyu@gmail.com}} \quad \href{mailto:shuxin.zhuang@my.cityu.edu.hk}{\texttt{shuxin.zhuang@my.cityu.edu.hk}}\par
Corresponding author\textsuperscript{*}\par}
}
\begin{abstract}
Task-generating recursive self-play enables language models to improve through iterative task generation and learning. However, its learning objective primarily focuses on performance over evolving curricula, without explicitly accounting for continued adherence to the principles governing valid reasoning and behavior. Models can improve overall task performance while becoming less reliable at following task principles they previously followed, a phenomenon we call \emph{principle forgetting}. We operationalize adherence to these principles as \emph{Constraint Fidelity}, covering Protocol, Grounding, and Representation. We propose Retention-Guided Self-Play (RGSP), a framework in which a Questioner generates reference tasks, a verification step validates candidate task-response pairs, and only tasks solvable by the current Solver are admitted into a dynamically refreshed reference bank. RGSP combines reference negative log-likelihood (NLL) with gradient projection to constrain learning updates that conflict with retained references. We evaluate RGSP on API-Bank, ZebraLogic, MATH, and DeepMath using Qwen and Gemma models. Results show improvements over Skill Self-Play across the evaluated domains. RGSP gains 4.61 percentage points on Qwen API-Bank and improves call-stage protocol adherence on BFCL. These findings highlight the importance of accounting for principle adherence alongside capability acquisition in recursive self-improvement. Code is available at \url{https://github.com/yurunsheng1/RGSP}.
\end{abstract}
\vspace{0.15em}
\begingroup
\setlength{\intextsep}{8pt}
\begin{figure}[!ht]
\centering
\captionsetup{font=footnotesize,skip=7pt}
\includegraphics[width=0.96\textwidth]{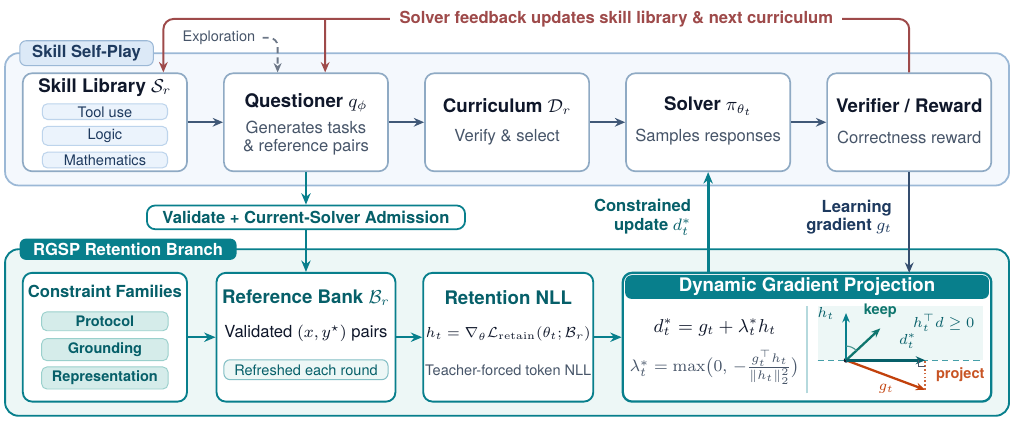}
\caption{\textbf{Skill Self-Play and the RGSP retention branch.} Skills and exploration guide task generation; Solver responses receive correctness rewards and inform subsequent curricula. The short blue loop shows the Skill Self-Play update. RGSP replaces this update with the teal branch: the Questioner generates references within prescribed constraint families, bank refresh follows the changing Solver, and retention NLL supplies $h_t$. The dynamic constraint combines $h_t$ with the learning gradient $g_t$, leaving compatible gradients unchanged and projecting conflicting ones.}
\label{fig:automatic_constraint}
\end{figure}
\endgroup
\clearpage

\section{Introduction}
Task-generating recursive self-play improves language models through successive rounds of task generation and solving. A Questioner proposes tasks, a Solver learns from verified rewards, and the updated Solver guides the next curriculum \citep{zhao2025absolutezero,huang2025rzero,huang2026skill}. Prior work shows that successive rounds can produce artificially complex tasks and unstable training dynamics \citep{bailey2026selfguidance,pu2026survive}. Reliable iteration depends on both the quality of generated tasks and the Solver's continued adherence to task principles: following prescribed rules, using the specified entities and values, and preserving the required answer representation.

However, since the Solver is optimized for performance on the current curriculum, constraints that are not tested by these tasks are not directly reinforced during training. As a result, the Solver may gradually lose adherence to such constraints while improving its performance on newly generated tasks. A valid logical solution must satisfy all stated premises. In a ZebraLogic puzzle that the initial model solves in every sampled response, Skill Self-Play produces a grid satisfying four clues but contradicting the fifth: two children whose houses must have one house between them are placed in adjacent houses (Table~\ref{tab:fidelity_cases}). We call this declining reliability in following previously satisfied task principles \emph{principle forgetting}, observed through violations of concrete task requirements.

Explicit principles, including human-specified values, rules, and behavioral guidelines, provide guidance for language-model reasoning and behavior. Constitutional AI uses such principles to guide self-critique and response revision \citep{bai2022constitutional}, SELF-ALIGN incorporates human-written principles into fine-tuning \citep{sun2023selfalign}, and Deliberative Alignment trains models to reason over safety specifications before responding \citep{guan2024deliberative}. However, whether models can maintain adherence to explicit principles throughout recursive self-improvement remains an open question.

We operationalize adherence to task principles as \emph{Constraint Fidelity}, measured through concrete, automatically checkable requirements. Its three dimensions are Protocol for rule compliance, Grounding for entity binding, and Representation for answer formatting.

A natural approach to preserving Constraint Fidelity while learning new tasks is constrained optimization, which aims to improve performance on new tasks while limiting degradation on reference examples \citep{lopezpaz2017gem,chaudhry2019agem}. In recursive self-play, a fixed reference bank cannot track newly mastered tasks or new instances of familiar principles as the Solver improves. This calls for constructing and refreshing references within the self-play loop and using them to constrain subsequent learning.

We introduce \emph{Retention-Guided Self-Play} (RGSP), a Questioner-driven framework that turns evolving references into adaptive learning constraints. The Questioner generates reference tasks that test Constraint Fidelity requirements. Validated tasks that the current Solver can solve replace a scheduled fraction of the reference bank along with their reference answers as the Solver and curriculum evolve. RGSP uses the negative log-likelihood (NLL) of banked reference answers to provide token-level supervision when correctness rewards are sparse, with its gradient defining a first-order constraint on learning updates. Under this constraint, compatible gradients pass unchanged while conflicting gradients receive the minimum projection correction. Correction strength adapts automatically to the current gradients so the Solver preserves prior constraints while improving across rounds.

Our contributions are threefold: (1) identifying principle forgetting during task-generating recursive self-play through violations on previously reliable tasks; (2) developing a Questioner-driven framework that couples refreshed fidelity references with adaptive gradient constraints; and (3) evaluating task performance and fidelity across two model families on API-Bank, ZebraLogic, and mathematics. For Qwen, RGSP improves accuracy over Skill Self-Play by 4.61 percentage points on API-Bank and 8.38 points on extra-large ZebraLogic puzzles (Tables~\ref{tab:main_results} and~\ref{tab:zebra_results}). It also raises call-stage protocol adherence by 8.12 points in the external BFCL evaluation (Table~\ref{tab:bfcl_protocol}). Ablations show that combining a refreshed bank with gradient projection outperforms fixed-bank and loss-addition variants.

\section{Related Work}
\label{sec:related}

\paragraph{Learning through self-play.}
Self-play spans response-level training and task-level curriculum generation. SPIN learns from differences between model-generated responses and human demonstrations \citep{chen2024spin}. Absolute Zero generates reasoning tasks with executable verification \citep{zhao2025absolutezero}, while R-Zero trains interacting Challenger and Solver models \citep{huang2025rzero}. Skill-conditioned approaches additionally evolve a library that guides task generation \citep{huang2026skill}. Our experiments use a task-generating loop with Group Relative Policy Optimization \citep{shao2024deepseekmath}. We study constraint fidelity within that loop, using generated and validated references to constrain the changing policy-learning objective.

\paragraph{Instability during self-improvement.}
Self-play can drift toward artificially complex tasks that exploit the Questioner's reward, motivating guidance toward useful problems \citep{bailey2026selfguidance}. In program prediction, \citet{pu2026survive} find that task admission affects whether self-play remains stable. In a different setting with frozen model weights, self-evolving agents can improve aggregate performance while shared prompt or workspace edits interfere with earlier tasks \citep{chen2026selfevolving}. We focus on a complementary failure: Solver updates can reduce adherence to constraints on previously solved tasks.

\paragraph{Principle-guided alignment.}
Recent alignment research has explored providing language models with explicit principles to guide their behavior. Constitutional AI uses human-specified principles to guide self-critique and response revision, as well as AI feedback for preference learning \citep{bai2022constitutional}. SELF-ALIGN incorporates human-written principles into response generation and model self-alignment with minimal human supervision \citep{sun2023selfalign}. Deliberative Alignment further trains models to recall and reason over explicit safety specifications before responding \citep{guan2024deliberative}. These approaches demonstrate how explicit principles can shape model behavior during alignment. Our work addresses a complementary question: whether models can maintain adherence to task principles as their policies and learning curricula evolve through recursive self-play. We study this adherence through verifiable task constraints.

\paragraph{Retention through gradient constraints.}
Gradient Episodic Memory addresses forgetting during sequential learning by constraining updates using previous experience \citep{lopezpaz2017gem}. A-GEM uses a single reference gradient to define a half-space constraint with a closed-form projection \citep{chaudhry2019agem}. To the best of our knowledge, no prior work has used Questioner-generated references to construct retention gradient constraints in task-generating recursive self-play. RGSP applies this projection between self-play learning and retention NLL, using Questioner-generated references whose gradients determine the feasible direction and correction strength.

\section{Preliminaries}
\label{sec:preliminaries}

\FloatBarrier
\subsection{Task-Generating Recursive Self-Play}

Task-generating recursive self-play evolves a curriculum alongside a solving policy \citep{zhao2025absolutezero,huang2025rzero}. Following \citet{huang2026skill}, we use a Questioner $q_\phi$, a Solver $\pi_\theta$, and a round-$r$ skill library $\mathcal S_r$. We index self-play rounds by $r$, Solver updates by $t$, and response tokens by $j$; $\theta^{(r)}$ denotes the Solver parameters at the start of round $r$. A task $(x,c)$ contains a prompt $x$ and verification information $c$, which is withheld from the Solver. The Solver observes $x$ and produces $y$; an evaluator returns $R(x,y,c)\in[0,1]$.

The Questioner receives rules, generation hints, and examples from a selected skill. A parallel exploration stream generates tasks without skill guidance. We verify candidate tasks and select those of suitable difficulty for the current Solver to form curriculum $\mathcal D_r$. Feedback from solving these tasks guides the revision, addition, and removal of skills \citep{huang2026skill}. Training on $\mathcal D_r$ yields the next Solver $\pi_{\theta^{(r+1)}}$. The updated Solver then provides feedback for the next round of task generation and skill refinement. This dependence of the next curriculum on the updated Solver makes the self-play loop recursive.

\FloatBarrier
\subsection{Questioner and Solver Objectives}

We use $J$ for expected-reward objectives to be maximized and $\mathcal L$ for training losses to be minimized. With the round-$r$ Solver fixed, define its expected task reward as
\begin{equation}
 v_r(x,c)=\E_{y\sim\pi_{\theta^{(r)}}(\cdot\mid x)}[R(x,y,c)].
\label{eq:task_success}
\end{equation}
The core Questioner reward favors admitted tasks of intermediate difficulty \citep{huang2026skill}:
\begin{equation}
 R_Q(x,c;\theta^{(r)})
 =a_r(x,c)\left(1-2\left|v_r(x,c)-\tfrac12\right|\right),
\label{eq:questioner_reward}
\end{equation}
where $a_r(x,c)=1$ if the task passes admission checks and $0$ otherwise. The Questioner maximizes
\begin{equation}
 J_Q(\phi)=\E_{s,\,(x,c)\sim q_\phi(\cdot\mid s)}
 [R_Q(x,c;\theta^{(r)})].
\label{eq:questioner_objective}
\end{equation}
The expectation covers skill-guided and exploratory generation. We estimate $v_r$ from sampled Solver responses; the Questioner reward is highest when $v_r=1/2$.

On the admitted curriculum, the Solver seeks higher expected reward:
\begin{equation}
 J_S(\theta)=\E_{(x,c)\sim\mathcal D_r,\,
 y\sim\pi_\theta(\cdot\mid x)}[R(x,y,c)].
\label{eq:solver_objective}
\end{equation}
Training alternates between generating tasks of intermediate difficulty for the current Solver and improving the Solver on those tasks.

Maximizing $J_S$ is equivalent to minimizing $-J_S$. In training, we optimize a sampled surrogate using Group Relative Policy Optimization (GRPO) \citep{shao2024deepseekmath}, which constructs advantages from rewards standardized within each response group. Let $\mathcal L_{\mathrm{GRPO}}$ denote the negative clipped policy surrogate. Including the reference-policy KL penalty gives the learning loss
\begin{equation}
\mathcal L_{\mathrm{learn}}(\theta;\mathcal D_r)
=\mathcal L_{\mathrm{GRPO}}(\theta;\mathcal D_r)
+\beta\widehat D_{\mathrm{KL}}(\pi_\theta\|\pi_{\mathrm{ref}}).
\label{eq:learn}
\end{equation}
Here $\mathcal D_r$ identifies the curriculum supplying the sampled rollout groups, $\widehat D_{\mathrm{KL}}$ is the sampled KL penalty, and $\beta$ is its weight. The rollout policy and samples are held fixed when differentiating the surrogate.

\paragraph{Preservation gap.}
The Questioner selects tasks based on the current Solver, and the Solver objective rewards average performance on those tasks. A decline in constraint adherence on tasks outside that curriculum contributes no direct reward penalty. This gap is visible in ZebraLogic: Gemma's overall accuracy improves after Skill Self-Play, yet a previously solved puzzle receives no correct responses, with completed grids violating multiple clues (Appendix~\ref{app:regression_cases}). Aggregate improvement can therefore coexist with principle forgetting. RGSP adds a retention constraint for requirements that the current curriculum may no longer test.

\section{Method}
\label{sec:method}

RGSP addresses principle forgetting in the Questioner--Solver loop of Section~\ref{sec:preliminaries}. We first define the checkable requirements to preserve and formulate retention as a learning constraint over a validated reference bank. The Questioner dynamically refreshes this bank as the Solver improves, and RGSP enforces the retention constraint using reference NLL and gradient projection. The overall RGSP framework is illustrated in Figure~\ref{fig:automatic_constraint}.

\FloatBarrier
\subsection{Constraint Fidelity}
\label{sec:fidelity}

Prior work has demonstrated that explicit principles can guide language-model behavior through self-critique and revision, principle-guided fine-tuning, and deliberation over safety specifications \citep{bai2022constitutional,sun2023selfalign,guan2024deliberative}. In recursive self-play, however, the Solver is optimized primarily for performance on the evolving curriculum, and principles not exercised by current tasks are not directly reinforced by task rewards. Consequently, improvements on current tasks do not necessarily ensure continued adherence to these principles. We study principles governing task behavior: following prescribed rules, grounding answers in the specified objects and values, and preserving the required representation. Each principle is instantiated by concrete, automatically checkable requirements in a task.

\par\smallskip
\noindent\begin{minipage}[t]{0.54\linewidth}
\vspace{0pt}\small
We define \textbf{Constraint Fidelity} as adherence to these principles, measured through concrete task requirements in three dimensions. \emph{Protocol} concerns rules the Solver must follow, as in verifiable instruction following \citep{zhou2023ifeval}. \emph{Grounding} concerns which object or value the Solver must use, as in binding an argument to the entity specified by the dialogue \citep{li2023apibank}. \emph{Representation} concerns how the Solver must express the answer, as in satisfying the parameter format specified by an interface \citep{skripko2025ifevalfc}.
\end{minipage}\hfill
\begin{minipage}[t]{0.43\linewidth}
\vspace{0pt}\small
\setlength{\fboxsep}{5pt}
\fcolorbox{fidelityteal!45}{fidelitypale}{%
\begin{minipage}{\dimexpr\linewidth-2\fboxsep-2\fboxrule\relax}
\setlength{\parskip}{3pt}
\textbf{Example.} Given $x=\tfrac12$, $y=\tfrac13$, compute $x^2$; output only a boxed reduced fraction.\par
\textbf{Correct:} $\boxed{\tfrac14}$.\par
\textbf{Protocol failure:} add an explanation.\par
\textbf{Grounding failure:} compute $y^2$ instead of the requested $x^2$, yielding $\boxed{\tfrac19}$.\par
\textbf{Representation failure:} output $\boxed{0.25}$.\par
\end{minipage}}
\end{minipage}
\par\smallskip
Table~\ref{tab:fidelity_cases} illustrates the general principle that a solution must satisfy all stated premises: a completed grid can satisfy most clues yet contradict a required relation.

\begin{table}[!ht]
\captionsetup{width=0.88\linewidth,skip=4pt}
\caption{\textbf{A logical principle violated after self-play.} Selected Gemma responses on ZebraLogic \texttt{3x3-36}. Here $p(a)$ is the position of the house containing child $a$. Whole-puzzle accuracy is reported separately below.}
\label{tab:fidelity_cases}
\centering\tablestyle
\renewcommand{\arraystretch}{1.10}
\begin{tabular}{@{}P{0.18\linewidth}P{\dimexpr0.70\linewidth-2\tabcolsep\relax}@{}}
\toprule
\textbf{Logical principle} & \textbf{A valid solution must satisfy all stated premises simultaneously.} \\
\midrule
Task requirement & One house lies between Meredith and Fred: $|p(\mathrm{Meredith})-p(\mathrm{Fred})|=2$. \\
Base output & Meredith: house 1; Fred: house 3. Distance $|1-3|=2$; the clue holds. \\
Skill Self-Play output & Meredith: house 2; Fred: house 1. Distance $|2-1|=1$; the clue is violated, although the other four clues hold. \\
\midrule
Correct full grids & Base: 8/8 \qquad Skill Self-Play: 4/8 \qquad RGSP: 7/8 \\
\bottomrule
\end{tabular}
\end{table}

\FloatBarrier
\subsection{Preservation as a Learning Constraint}
\label{sec:preservation_constraint}
The requirements in Section~\ref{sec:fidelity} specify which behaviors to preserve. We represent them with a bank of task--response pairs whose responses satisfy the relevant checks. For example, a reference tool call binds its arguments to the intended entities in the dialogue. Preserving fidelity then means maintaining the Solver's ability to produce such responses while it learns from new tasks.

Let $p_\theta(x,c)$ denote the probability of satisfying a task's requirements. An ideal update maintains $p_{\theta_{t+1}}(x,c) \geq p_{\theta_t}(x,c)$ on previously mastered tasks. Checking this condition at every update requires repeated sampling, so we use the negative log-likelihood of validated reference responses as a retention surrogate (Section~\ref{sec:retention_objective}).

Adding rule rewards can encourage satisfying easy checks while leaving the task unsolved, and their mixing weights determine how much learning can trade off against preservation. We instead place an explicit bound on the retention loss. For a fixed curriculum $\mathcal D$, reference bank $\mathcal B$, and reference parameters $\bar\theta$, this gives
\begin{equation}
\begin{aligned}
\min_{\theta}\quad &\mathcal L_{\mathrm{learn}}(\theta;\mathcal D)\\
\text{s.t.}\quad &\mathcal L_{\mathrm{retain}}(\theta;\mathcal B)
\leq\mathcal L_{\mathrm{retain}}(\bar\theta;\mathcal B).
\end{aligned}
\label{eq:static_preservation}
\end{equation}
The task requirements determine which responses enter $\mathcal B$. The constraint requires their aggregate NLL to stay at or below its value at $\bar\theta$, while the learning objective improves performance on $\mathcal D$.

\FloatBarrier
\subsection{Questioner-Generated References and Dynamic Constraints}
\label{sec:automatic_constraint}

\paragraph{Why must the reference evolve?}
As the Solver improves through recursive self-play, the set of tasks it can solve changes. A fixed reference bank remains tied to an earlier Solver and a fixed set of task instances. We therefore refresh references with new Questioner-generated tasks that the current Solver can solve while satisfying the prescribed constraints. New tasks test the same requirements in different contexts and add behaviors acquired during self-play to the preservation objective. The bank changes between rounds; its gradient is recomputed at each Solver update.

\paragraph{Questioner-generated references.}
We specify the requirements to preserve (Protocol, Grounding, and Representation) and ask the current Questioner to generate new tasks and reference answers that exercise them. We validate the proposed answers and check whether the current Solver can solve each task before training on the new curriculum. Passing task--response pairs form a candidate set $\mathcal A_r$. A scheduled subset $\mathcal B_r^{\mathrm{in}}\subseteq\mathcal A_r$ replaces selected old entries $\mathcal B_r^{\mathrm{out}}$:
\begin{equation}
\mathcal B_r=(\mathcal B_{r-1}\setminus\mathcal B_r^{\mathrm{out}})\cup\mathcal B_r^{\mathrm{in}},
\qquad |\mathcal B_r^{\mathrm{out}}|=|\mathcal B_r^{\mathrm{in}}|.
\label{eq:bank_update}
\end{equation}
Replacing a fraction of the bank adds newly solved tasks while retaining earlier examples and keeping the bank size fixed. Domain-specific targets and schedules appear in Appendix~\ref{app:retention_settings}.

At each update, we apply Eq.~\eqref{eq:static_preservation} to the current curriculum $\mathcal D_r$ and reference bank $\mathcal B_r$, setting $\bar\theta=\theta_t$. The constraint therefore compares retention loss before and after the proposed update on the same references. Training estimates this constraint using a sample from the current bank. Section~\ref{sec:constraint_solution} derives the corresponding gradient constraint.

\FloatBarrier
\subsection{Retention Objective and the NLL Surrogate}
\label{sec:retention_objective}

The constraint in Eq.~\eqref{eq:static_preservation} needs a differentiable measure of how well the Solver retains validated responses that satisfy the task requirements. Correctness rewards provide sparse, response-level feedback and require sampling new completions. Negative log-likelihood (NLL) instead evaluates the reference responses directly, supplying token-level supervision and a reference gradient at each update. It captures decreases in their probability even before decoded correctness changes. We therefore use reference NLL as the retention surrogate.

The current bank $\mathcal B_r$ contains validated task--response pairs $(x,y^\star)$, where $x$ is the prompt and $y^\star$ is the reference response. Let $N_r=\sum_{(x,y^\star)\in\mathcal B_r}|y^\star|$ denote the number of target tokens in the bank. We define the retention loss as
\begin{equation}
\mathcal L_{\mathrm{retain}}(\theta;\mathcal B_r)
=-\frac{1}{N_r}\sum_{(x,y^\star)\in\mathcal B_r}\sum_{j=1}^{|y^\star|}
\log\pi_\theta(y^\star_j\mid x,y^\star_{<j}).
\label{eq:retain}
\end{equation}
Teacher forcing conditions each prediction on the reference target prefix $y^\star_{<j}$. Training estimates the loss and its gradient on sampled references (Appendix~\ref{app:projection_details}); the resulting retention gradient determines which learning directions satisfy the first-order constraint.

\FloatBarrier
\subsection{Solving the Dynamic Constraint}
\label{sec:constraint_solution}

Following GEM and A-GEM \citep{lopezpaz2017gem,chaudhry2019agem}, we approximate the retention-loss constraint to first order and correct learning gradients that violate it. Let $g_t$ and $h_t$ denote the learning and retention gradients sampled from $\mathcal D_r$ and $\mathcal B_r$, respectively, and evaluated at $\theta_t$. Under the descent update $\theta_{t+1}=\theta_t-\eta d$, the first-order change in retention loss is $-\eta h_t^\top d$, so preservation requires $h_t^\top d\geq0$. We obtain the closest feasible direction to $g_t$ using the A-GEM half-space projection:
\begin{equation}
\begin{aligned}
 d_t^*&=g_t+\lambda_t^*h_t,\\
 \lambda_t^*&=\max\left\{0,-\frac{g_t^\top h_t}{\|h_t\|_2^2}\right\}.
\end{aligned}
\label{eq:dynamic_multiplier}
\end{equation}
For $h_t=0$, we set $\lambda_t^*=0$. Compatible learning gradients pass through unchanged; conflicting gradients receive only the correction needed to reach the constraint boundary. Recomputing $h_t$ and $\lambda_t^*$ at each update adapts both the constraint direction and correction strength to the current Solver and references.

Appendix~\ref{app:projection_details} gives the first-order approximation and projection derivation.

\begin{algorithm}[!htbp]
\caption{Retention-Guided Self-Play (RGSP)}
\label{alg:method}
\begin{algorithmic}[1]
\REQUIRE Questioner, Solver, skill library; initial reference bank $\mathcal B_0$
\FOR{each self-play round $r$}
  \STATE Update the Questioner and construct curriculum $\mathcal D_r$.
  \STATE Form $\mathcal B_r$ by refreshing references when scheduled.
  \FOR{each Solver update $t$}
    \STATE Sample generated tasks from $\mathcal D_r$ and references from $\mathcal B_r$.
    \STATE Compute $g_t$ and reference gradient $h_t$ at $\theta_t$.
    \STATE Compute $\lambda_t^*,d_t^*$ by Eq.~\eqref{eq:dynamic_multiplier}.
    \STATE Update the Solver using $d_t^*$ (keep $g_t$ if $h_t=0$).
  \ENDFOR
  \STATE Update the skill library from execution feedback.
\ENDFOR
\end{algorithmic}
\end{algorithm}

\section{Experiments}
We compare task accuracy and constraint violations, then test how bank refresh and gradient projection affect learning across self-play rounds.

\begin{table}[!htbp]
\caption{\textbf{Tool use: API-Bank accuracy (\%, avg@8).} Values are mean $\pm$ sampling SD across eight accuracies, each using one response per task. Bold marks the better trained model for each backbone.}
\label{tab:main_results}
\centering\tablestyle\setlength{\tabcolsep}{5pt}\renewcommand{\arraystretch}{1.20}
\begin{tabular*}{\textwidth}{@{\extracolsep{\fill}}llrrrr@{}}
\toprule
\textbf{Backbone} & \textbf{Method} & \textbf{Level 1} & \textbf{Level 2} & \textbf{Level 3} & \textbf{Overall} \\
\midrule
Qwen & Base & 58.33\std{1.58} & 41.79\std{3.99} & 35.31\std{2.26} & 51.42\std{0.88} \\
 & Skill Self-Play & 61.90\std{0.87} & 53.54\std{4.02} & 41.79\std{1.57} & 56.55\std{0.65} \\
 & \textbf{RGSP (Ours)} & \textbf{67.70}\std{1.60} & \textbf{54.66}\std{2.98} & \textbf{44.56}\std{1.07} & \textbf{61.16}\std{1.22} \\
\midrule
\addlinespace[2pt]
Gemma & Base & 70.43\std{0.57} & 59.33\std{1.32} & 45.80\std{1.53} & 63.78\std{0.66} \\
 & Skill Self-Play & 70.83\std{0.53} & \textbf{61.01}\std{0.96} & 48.85\std{1.15} & 64.91\std{0.46} \\
 & \textbf{RGSP (Ours)} & \textbf{71.05}\std{0.52} & 60.82\std{1.32} & \textbf{50.57}\std{0.89} & \textbf{65.41}\std{0.51} \\
\bottomrule
\end{tabular*}
\end{table}

\begin{table}[!htbp]
\caption{\textbf{Logical reasoning: ZebraLogic accuracy (\%, avg@8).} Following \citet{huang2026skill}, puzzles are grouped by search-space size $S=(H!)^A$, with $H$ houses and $A$ attributes. Our evaluations report mean $\pm$ sampling SD; a response is correct only if the entire grid matches the solution. Base reports the initial-model evaluation used for RGSP.}
\label{tab:zebra_results}
\centering\tablestyle\setlength{\tabcolsep}{5pt}\renewcommand{\arraystretch}{1.20}
\begin{tabular*}{\textwidth}{@{\extracolsep{\fill}}llrrrrr@{}}
\toprule
\textbf{Backbone} & \textbf{Method} & \textbf{Overall} & \textbf{Small} & \textbf{Medium} & \textbf{Large} & \textbf{X-Large} \\
 & & & \scriptsize $S<10^3$ & \scriptsize $10^3\leq S<10^6$ & \scriptsize $10^6\leq S<10^9$ & \scriptsize $S\geq10^9$ \\
\midrule
Qwen & Base & 73.53\std{1.13} & 97.30\std{0.82} & 89.11\std{1.15} & 64.88\std{2.66} & 22.31\std{3.31} \\
 & Skill Self-Play & 76.91\std{0.84} & 98.09\std{0.49} & 92.86\std{0.76} & 70.62\std{3.60} & 27.00\std{2.70} \\
 & \textbf{RGSP (Ours)} & \textbf{79.76}\std{0.61} & \textbf{98.55}\std{0.44} & \textbf{93.17}\std{1.17} & \textbf{75.31}\std{1.22} & \textbf{35.38}\std{0.95} \\
\midrule
\addlinespace[2pt]
Gemma & Base & 46.86\std{1.10} & 89.30\std{1.55} & 51.34\std{3.05} & 17.44\std{1.32} & 2.13\std{0.79} \\
 & Skill Self-Play & 62.66\std{0.79} & 96.95\std{0.49} & 79.02\std{1.70} & 38.63\std{2.52} & 8.94\std{1.50} \\
 & \textbf{RGSP (Ours)} & \textbf{63.78}\std{0.88} & \textbf{97.15}\std{0.70} & \textbf{79.78}\std{2.47} & \textbf{41.44}\std{2.83} & \textbf{10.31}\std{1.71} \\
\bottomrule
\end{tabular*}
\end{table}

\begin{table}[!htbp]
\captionsetup{width=0.82\linewidth}
\caption{\textbf{Mathematical reasoning: final accuracy (\%, avg@8).} Values are mean $\pm$ sampling SD across eight accuracies, each using one response per task. SD measures decoding variability. Bold marks the better trained model for each backbone.}
\label{tab:math_results}
\centering\tablestyle\setlength{\tabcolsep}{5pt}\renewcommand{\arraystretch}{1.20}
\begin{tabular*}{0.82\linewidth}{@{\extracolsep{\fill}}llrr@{}}
\toprule
\textbf{Backbone} & \textbf{Method} & \textbf{MATH} & \textbf{DeepMath} \\
\midrule
Qwen & Base & 97.39\std{0.36} & 83.40\std{2.95} \\
 & Skill Self-Play & 97.58\std{0.49} & 84.47\std{2.30} \\
 & \textbf{RGSP (Ours)} & \textbf{97.66}\std{0.39} & \textbf{84.86}\std{2.50} \\
\midrule
\addlinespace[2pt]
Gemma & Base & 66.60\std{1.09} & 46.78\std{6.07} \\
 & Skill Self-Play & 96.09\std{0.84} & 81.93\std{2.38} \\
 & \textbf{RGSP (Ours)} & \textbf{96.78}\std{0.60} & \textbf{84.08}\std{1.10} \\
\bottomrule
\end{tabular*}
\end{table}

\paragraph{Task families.}
We evaluate tool use on API-Bank \citep{li2023apibank}, complete-grid reasoning on ZebraLogic \citep{lin2025zebralogic}, and mathematics on MATH \citep{hendrycks2021math} and DeepMath \citep{he2025deepmath}. Dataset sizes and splits appear in Appendix~\ref{app:evaluation_details}.

\paragraph{Models and methods.}
We compare Base (the initial model), Skill Self-Play without retention, and RGSP on Qwen3-4B-Instruct-2507 \citep{qwen3technicalreport} and Gemma-4-E4B-it \citep{gemmateam2026gemma4}. Appendix~\ref{app:reference_models} provides published reference-model comparisons; Section~\ref{sec:addition_ablation} evaluates RGSP without projection.

\paragraph{Evaluation protocol.}
We evaluate the final models after five self-play rounds, using eight responses per problem at temperature 1 (avg@8). We report the mean and sample SD of eight accuracies, each taking response $j$ for every task. Each configuration has one training run, so SD measures decoding variability. Published scores retain their original protocols. Appendix~\ref{app:qwen_settings} gives decoding settings.

\paragraph{Training configuration.}
Both the Questioner and Solver are trained with GRPO \citep{shao2024deepseekmath}. For each backbone and domain, Skill Self-Play follows RGSP in initialization, reward, optimizer, learning-rate schedule, and task-generation rules, replacing retention examples with main-task groups. Update schedules and allocations appear in Appendix~\ref{app:aligned_protocol}; reference construction and sampling appear in Appendix~\ref{app:retention_settings}. All experiments use eight NVIDIA H200 GPUs.

\FloatBarrier
\subsection{Main Results}
\label{sec:main_results}

\paragraph{Tool-call prediction.}
RGSP exceeds Skill Self-Play on API-Bank for both backbones, with larger gains for Qwen (Table~\ref{tab:main_results}). Qwen improves across all task levels; Gemma gains on Levels 1 and 3.

\paragraph{Logical reasoning.}
Both methods improve over Base on ZebraLogic, and RGSP exceeds Skill Self-Play across every search-space scale for both backbones (Table~\ref{tab:zebra_results}). Gains extend to most puzzle-size groups, with particularly large improvements on several larger Qwen puzzles (Appendix~\ref{app:zebra_breakdown}).

\begin{figure}[!htbp]
\centering
\includegraphics[width=\textwidth]{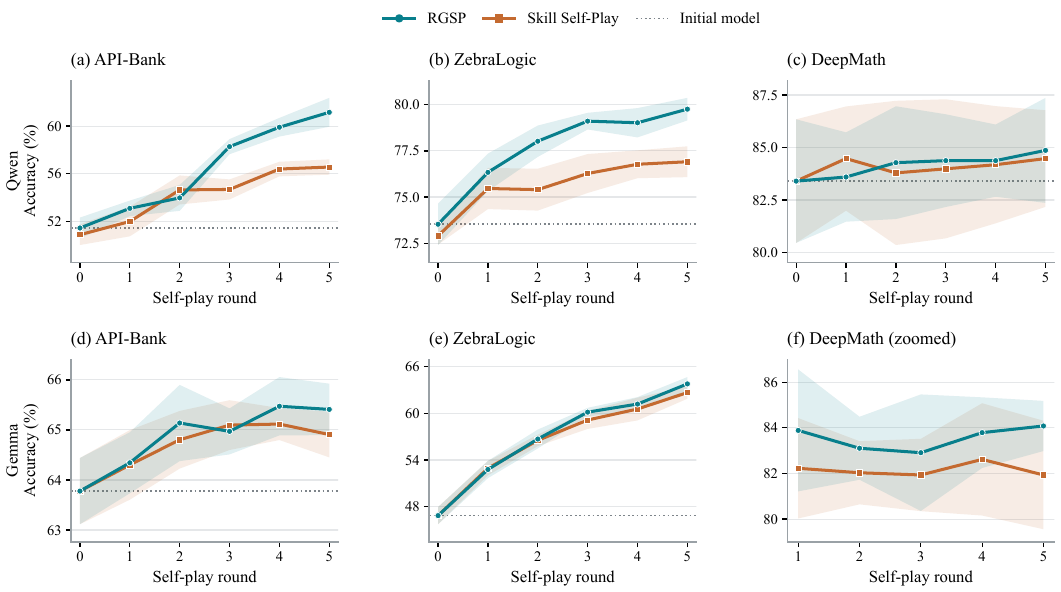}
\caption{\textbf{Round-wise benchmark performance (avg@8).} Rows correspond to Qwen (top) and Gemma (bottom). Results show means with $\pm$ one sampling SD; dotted lines mark initial-model accuracy. Panel (f) zooms in on rounds 1--5 for Gemma DeepMath. Qwen decoding configurations are given in Appendix~\ref{app:qwen_settings}. Round 0 denotes the initial model; rounds 1--5 denote completed self-play rounds.}
\label{fig:learning_curves}
\end{figure}

\paragraph{Mathematical reasoning.}
RGSP improves over Skill Self-Play on both mathematical benchmarks, with modest gains for Qwen and larger gains for Gemma (Table~\ref{tab:math_results}). It also outperforms Skill Self-Play after every round for Gemma on DeepMath (Figure~\ref{fig:learning_curves}).

\paragraph{Learning across rounds.}
Figure~\ref{fig:learning_curves} reports accuracy before training and after each of five self-play rounds. Gemma gains most of its DeepMath accuracy after the first round, while ZebraLogic improves across rounds; Qwen DeepMath fluctuates within a narrower range. On Gemma API-Bank, RGSP exceeds Skill Self-Play after four of the five rounds.

\FloatBarrier
\subsection{Behavioral Constraint Fidelity}
\label{sec:learning_retention}

We measure violations of concrete task requirements. Comparing model responses to the same ZebraLogic puzzles reveals principle forgetting on previously reliable tasks. An external BFCL evaluation tests protocol adherence and argument grounding after API-Bank training.

\paragraph{Observed ZebraLogic cases.}
Table~\ref{tab:fidelity_cases} shows a concrete constraint violation: the clue requires one house between Meredith and Fred, but a Skill Self-Play output places them in adjacent houses. RGSP preserves more correct responses on this previously reliable puzzle. Appendix~\ref{app:zebra_fidelity_protocol} describes the benchmark subset and clue-checking protocol.

\paragraph{Qwen ZebraLogic test-set violations.}
On ZebraLogic test puzzles, RGSP reduces Protocol violations and checked Grounding violations relative to Skill Self-Play, while Representation violations change little (Table~\ref{tab:qwen_zebra_fidelity}). These reductions accompany higher complete-grid accuracy. Grounding and Representation comparisons use response positions assessable for both models; Appendix~\ref{app:qwen_zebra_fidelity} describes the scoring procedure.

\begin{table}[!htbp]
\captionsetup{width=0.76\linewidth}
\caption{\textbf{Qwen ZebraLogic constraint violations (\%, $\downarrow$).} Protocol uses all 8,000 responses per model. Grounding and Representation use the common assessable question--sample positions (6,915 and 7,312, respectively); Grounding covers executable clue checks.}
\label{tab:qwen_zebra_fidelity}
\centering\tablestyle
\begin{tabular*}{0.76\linewidth}{@{\extracolsep{\fill}}lrr@{}}
\toprule
\textbf{Requirement} & \textbf{Skill Self-Play} & \textbf{RGSP} \\
\midrule
Protocol & 8.26 & \textbf{5.99} \\
Grounding & 8.23 & \textbf{6.19} \\
Representation & 14.31 & 14.15 \\
\bottomrule
\end{tabular*}
\end{table}

\paragraph{Call-stage protocol on BFCL.}
We evaluate Qwen3-4B-Instruct-2507 and the final models trained on API-Bank on 100 questions each from the Berkeley Function Calling Leaderboard (BFCL) v4's \texttt{multiple} and \texttt{live\_multiple} subsets \citep{patil2025bfcl}. Each prompt asks for one call from 2--10 candidate tools, with no final answer. We sample eight responses per question at temperature~1. The call scorer compares one parsed tool name and its arguments with the reference and can give credit to a correct call that also includes a final answer.

\begin{table}[!htbp]
\caption{\textbf{Call-stage protocol and accuracy on BFCL.} Each Qwen model produces 1,600 responses. Error counts are per response. Argument errors are counted among the 1,374, 1,539, and 1,545 responses with exactly one parsed call to the correct tool for Base, Skill Self-Play, and RGSP, respectively.}
\label{tab:bfcl_protocol}
\centering\tablestyle
\begin{tabular*}{\columnwidth}{@{\extracolsep{\fill}}p{0.47\columnwidth}rrr@{}}
\toprule
\textbf{Measure} & \textbf{Base} & \textbf{\shortstack{Skill\\Self-Play}} & \textbf{RGSP} \\
\midrule
Call-stage protocol pass (\%) $\uparrow$ & 78.44 & 88.13 & \textbf{96.25} \\
Extra \texttt{<response>} $\downarrow$ & 120 & 190 & \textbf{60} \\
Argument errors (correct tool) $\downarrow$ & \textbf{127} & 168 & 165 \\
Multiple parsed calls $\downarrow$ & \textbf{4} & 13 & 7 \\
Original call accuracy (\%) $\uparrow$ & 77.94 & 85.69 & \textbf{86.25} \\
\bottomrule
\end{tabular*}
\end{table}

A response passes the call-stage protocol if it contains exactly one \texttt{<tool\_call>} block enclosing a valid JSON object with a string \texttt{name} and an object \texttt{parameters}, and contains no \texttt{<response>} tag. Relative to Skill Self-Play, RGSP improves protocol adherence and produces fewer unwanted final-answer tags (Table~\ref{tab:bfcl_protocol}). Call accuracy improves slightly, while wrong-tool selections among single-call responses remain unchanged.

\FloatBarrier
\subsection{Ablations}
\label{sec:addition_ablation}

\textbf{RGSP without projection} retains reference generation, bank maintenance, and retention NLL, but directly adds the learning and retention losses:
\begin{equation}
\begin{aligned}
\mathcal L_{\mathrm{add}}(\theta)
 &=\mathcal L_{\mathrm{learn}}(\theta;\mathcal D_r)
   +\alpha\mathcal L_{\mathrm{retain}}(\theta;\mathcal B_r),\\
 d_t^{\mathrm{add}}&=g_t+\alpha h_t.
\end{aligned}
\label{eq:addition_ablation}
\end{equation}
\paragraph{Bank refresh and update rule on API-Bank.}
We compare fixed and dynamic 256-reference banks under NLL addition ($\alpha=0.5$) and projection (Eq.~\eqref{eq:dynamic_multiplier}) on Qwen API-Bank. Training settings appear in Appendix~\ref{app:api_retention_ablation}.

\begin{table}[!htbp]
\captionsetup{width=0.76\linewidth}
\caption{\textbf{Reference maintenance and update rules on Qwen API-Bank.} Final accuracy (\%, avg@8), mean $\pm$ sampling SD. NLL addition uses $\alpha=0.5$. Dynamic bank with projection is RGSP.}
\label{tab:api_retention_ablation}
\centering\tablestyle
\begin{tabular*}{0.76\linewidth}{@{\extracolsep{\fill}}lrr@{}}
\toprule
\textbf{Reference bank} & \textbf{NLL addition} & \textbf{Projection} \\
\midrule
Fixed & 59.63\std{0.82} & 57.64\std{0.81} \\
Dynamic & 59.74\std{1.28} & \textbf{61.16}\std{1.22} \\
\bottomrule
\end{tabular*}
\end{table}

Bank refresh yields a larger accuracy gain under projection than under NLL addition. Combining a dynamic bank with projection achieves the highest final accuracy (Table~\ref{tab:api_retention_ablation}).

For Gemma ZebraLogic, we use $\alpha=0.05$ and Questioner-generated references with 2--6 houses and attributes, without fixed family quotas. Each round has ten Solver updates (Appendix~\ref{app:zebra_refresh_runs}).

\begin{table}[!htbp]
\captionsetup{width=0.76\linewidth}
\caption{\textbf{Projection ablation on ZebraLogic.} Gemma accuracy (\%, avg@8) with Questioner-generated references without family quotas. Values are mean $\pm$ sampling SD. Base accuracy is $46.86\pm 1.10$\%.}
\label{tab:projection_ablation}
\centering\tablestyle
\begin{tabular*}{0.76\linewidth}{@{\extracolsep{\fill}}lrr@{}}
\toprule
\textbf{Method} & \textbf{Round 1} & \textbf{Round 5} \\
\midrule
Without projection ($\alpha=0.05$) & 22.63\std{1.27} & 54.53\std{0.54} \\
RGSP & \textbf{53.38}\std{0.99} & \textbf{65.29}\std{1.09} \\
\bottomrule
\end{tabular*}
\end{table}

Projection outperforms NLL addition after both the first and final rounds on Gemma ZebraLogic (Table~\ref{tab:projection_ablation}).

\paragraph{Dynamic reference maintenance.}
We compare projection with a fixed bank of 256 references against RGSP's refreshed bank, using Questioner-generated references without family quotas.

\begin{table}[!htbp]
\captionsetup{width=0.76\linewidth}
\caption{\textbf{Reference maintenance on ZebraLogic.} Final Gemma accuracy (\%, avg@8), mean $\pm$ sampling SD. Projection variants use Questioner-generated references without family quotas.}
\label{tab:bank_refresh_ablation}
\centering\tablestyle
\begin{tabular*}{0.76\linewidth}{@{\extracolsep{\fill}}p{0.52\linewidth}r@{}}
\toprule
\textbf{Method} & \textbf{Final accuracy} \\
\midrule
Skill Self-Play & 62.66\std{0.79} \\
Fixed bank + projection & 52.29\std{1.27} \\
RGSP: dynamic bank + projection & \textbf{65.29}\std{1.09} \\
\bottomrule
\end{tabular*}
\end{table}

Refreshing the bank substantially improves final Gemma ZebraLogic accuracy over the fixed-bank projection variant (Table~\ref{tab:bank_refresh_ablation}). Figure~\ref{fig:ablation_curves} shows trajectories; Appendix~\ref{app:zebra_refresh_runs} gives configurations.

\FloatBarrier
\subsection{Gradient Conflict Analysis}
\label{sec:gradient_conflict}

Projection activates in 16 of 50 Solver updates in Qwen mathematical RGSP and satisfies the half-space constraint up to numerical precision (Table~\ref{tab:gradient_conflict}). In a separate Qwen API-Bank run, full-bank NLL decreases from the start to the end of every round under AdamW updates \citep{loshchilov2019adamw}, with references fixed within rounds and refreshed between them (Table~\ref{tab:fullbank_nll}).

\begin{table}[!htbp]
\centering
\begin{minipage}[t]{0.48\linewidth}
\captionsetup{width=\linewidth,skip=4pt}
\begin{minipage}[t][4.1\baselineskip][t]{\linewidth}
\caption{\textbf{Dynamic constraint activation.} Qwen mathematical RGSP has ten updates per round. The minimum post-projection inner product is $-1.41\times10^{-9}$.}
\label{tab:gradient_conflict}
\end{minipage}
\centering\tablestyle
\renewcommand{\arraystretch}{1.04}
\setlength{\tabcolsep}{3pt}
\begin{tabular*}{\linewidth}{@{\extracolsep{\fill}}lr@{}}
\toprule
\textbf{Round} & \textbf{Projected updates, $n/N$ (\%)} \\
\midrule
1 & 5/10 (50\%) \\
2 & 4/10 (40\%) \\
3 & 2/10 (20\%) \\
4 & 3/10 (30\%) \\
5 & 2/10 (20\%) \\
\bottomrule
\end{tabular*}
\end{minipage}
\hfill
\begin{minipage}[t]{0.48\linewidth}
\captionsetup{width=\linewidth,skip=4pt}
\begin{minipage}[t][4.1\baselineskip][t]{\linewidth}
\caption{\textbf{Training-bank retention NLL on Qwen API-Bank.} Token-weighted NLL includes EOS and is computed over all 256 references in each round's training bank, before and after 15 Solver updates. Lower is better.}
\label{tab:fullbank_nll}
\end{minipage}
\centering\tablestyle
\renewcommand{\arraystretch}{1.04}
\setlength{\tabcolsep}{3pt}
\begin{tabular*}{\linewidth}{@{\extracolsep{\fill}}lrr@{}}
\toprule
\textbf{Round} & \textbf{Start NLL} & \textbf{End NLL} \\
\midrule
1 & 1.54325 & 1.44710 \\
2 & 1.42436 & 1.34230 \\
3 & 1.34436 & 1.31136 \\
4 & 1.32753 & 1.29043 \\
5 & 1.31588 & 1.29140 \\
\bottomrule
\end{tabular*}
\end{minipage}
\end{table}

\begin{samepage}
\section{Conclusion}
We identify principle forgetting in task-generating recursive self-play: overall accuracy can improve while the Solver violates requirements it previously satisfied. We introduce RGSP to preserve Constraint Fidelity during continued learning. As the Solver improves, the Questioner refreshes the bank with validated tasks that the current Solver can solve. Reference NLL defines a first-order gradient constraint whose direction and correction strength adapt at each update. Across Qwen and Gemma, RGSP improves accuracy on API-Bank, ZebraLogic, and mathematics relative to Skill Self-Play. It also reduces checked clue violations on previously reliable Gemma ZebraLogic puzzles and improves Qwen's call-stage protocol adherence on BFCL. In the API-Bank ablation, combining bank refresh with projection achieves the highest accuracy.

\end{samepage}

\bibliography{references}

@inproceedings{patil2025bfcl,
  title={The Berkeley Function Calling Leaderboard ({BFCL}): From Tool Use to Agentic Evaluation of Large Language Models},
  author={Patil, Shishir G. and Mao, Huanzhi and Yan, Fanjia and Ji, Charlie Cheng-Jie and Suresh, Vishnu and Stoica, Ion and Gonzalez, Joseph E.},
  booktitle={Proceedings of the 42nd International Conference on Machine Learning},
  series={Proceedings of Machine Learning Research},
  volume={267},
  pages={48371--48392},
  year={2025},
  url={https://proceedings.mlr.press/v267/patil25a.html}
}

@misc{huang2026skill,
  title={Skill Self-Play: Pushing the Frontier of {LLM} Capability with Co-Evolving Skills},
  author={Huang, Siyuan and Cheng, Pengyu and Liu, Haotian and Chen, Tao and Liu, Yihao and Ni, Jingwei and Zhou, Shijie and Yang, Ziyi and Jiang, Gangwei and Zhou, Mengyu and Cheng, Yu and Jiang, Xiaoxi and Jiang, Guanjun},
  year={2026},
  eprint={2607.22529},
  archivePrefix={arXiv},
  url={https://arxiv.org/abs/2607.22529}
}

@misc{shao2024deepseekmath,
  title={{DeepSeekMath}: Pushing the Limits of Mathematical Reasoning in Open Language Models},
  author={Shao, Zhihong and Wang, Peiyi and Zhu, Qihao and Xu, Runxin and Song, Junxiao and Bi, Xiao and Zhang, Haowei and Zhang, Mingchuan and Li, Y. K. and Wu, Y. and Guo, Daya},
  year={2024},
  eprint={2402.03300},
  archivePrefix={arXiv},
  url={https://arxiv.org/abs/2402.03300}
}

@inproceedings{chaudhry2019agem,
  title={Efficient Lifelong Learning with {A-GEM}},
  author={Chaudhry, Arslan and Ranzato, Marc'Aurelio and Rohrbach, Marcus and Elhoseiny, Mohamed},
  booktitle={International Conference on Learning Representations},
  year={2019},
  url={https://arxiv.org/abs/1812.00420}
}

@inproceedings{loshchilov2019adamw,
  title={Decoupled Weight Decay Regularization},
  author={Loshchilov, Ilya and Hutter, Frank},
  booktitle={International Conference on Learning Representations},
  year={2019},
  url={https://arxiv.org/abs/1711.05101}
}

@inproceedings{li2023apibank,
  title={{API-Bank}: A Comprehensive Benchmark for Tool-Augmented {LLM}s},
  author={Li, Minghao and Zhao, Yingxiu and Yu, Bowen and Song, Feifan and Li, Hangyu and Yu, Haiyang and Li, Zhoujun and Huang, Fei and Li, Yongbin},
  booktitle={Proceedings of the 2023 Conference on Empirical Methods in Natural Language Processing},
  pages={3102--3116},
  year={2023},
  url={https://aclanthology.org/2023.emnlp-main.187/}
}

@inproceedings{lin2025zebralogic,
  title={{ZebraLogic}: On the Scaling Limits of {LLM}s for Logical Reasoning},
  author={Lin, Bill Yuchen and Le Bras, Ronan and Richardson, Kyle and Sabharwal, Ashish and Poovendran, Radha and Clark, Peter and Choi, Yejin},
  booktitle={Proceedings of the 42nd International Conference on Machine Learning},
  volume={267},
  pages={37889--37905},
  year={2025},
  publisher={PMLR},
  url={https://proceedings.mlr.press/v267/lin25i.html}
}

@misc{hendrycks2021math,
  title={Measuring Mathematical Problem Solving With the {MATH} Dataset},
  author={Hendrycks, Dan and Burns, Collin and Kadavath, Saurav and Arora, Akul and Basart, Steven and Tang, Eric and Song, Dawn and Steinhardt, Jacob},
  year={2021},
  eprint={2103.03874},
  archivePrefix={arXiv},
  url={https://arxiv.org/abs/2103.03874}
}

@inproceedings{lopezpaz2017gem,
  title={Gradient Episodic Memory for Continual Learning},
  author={Lopez-Paz, David and Ranzato, Marc'Aurelio},
  booktitle={Advances in Neural Information Processing Systems},
  year={2017},
  url={https://arxiv.org/abs/1706.08840}
}

@misc{chen2024spin,
  title={Self-Play Fine-Tuning Converts Weak Language Models to Strong Language Models},
  author={Chen, Zixiang and Deng, Yihe and Yuan, Huizhuo and Ji, Kaixuan and Gu, Quanquan},
  year={2024},
  eprint={2401.01335},
  archivePrefix={arXiv},
  url={https://arxiv.org/abs/2401.01335}
}

@misc{zhao2025absolutezero,
  title={Absolute Zero: Reinforced Self-play Reasoning with Zero Data},
  author={Zhao, Andrew and Wu, Yiran and Yue, Yang and Wu, Tong and Xu, Quentin and Yue, Yang and Lin, Matthieu and Wang, Shenzhi and Wu, Qingyun and Zheng, Zilong and Huang, Gao},
  year={2025},
  eprint={2505.03335},
  archivePrefix={arXiv},
  url={https://arxiv.org/abs/2505.03335}
}

@misc{huang2025rzero,
  title={{R-Zero}: Self-Evolving Reasoning {LLM} from Zero Data},
  author={Huang, Chengsong and Yu, Wenhao and Wang, Xiaoyang and Zhang, Hongming and Li, Zongxia and Li, Ruosen and Huang, Jiaxin and Mi, Haitao and Yu, Dong},
  year={2025},
  eprint={2508.05004},
  archivePrefix={arXiv},
  url={https://arxiv.org/abs/2508.05004}
}

@misc{gemmateam2026gemma4,
  title={{Gemma 4 Technical Report}},
  author={{Gemma Team}},
  year={2026},
  eprint={2607.02770},
  archivePrefix={arXiv},
  primaryClass={cs.CL},
  url={https://arxiv.org/abs/2607.02770}
}

@misc{qwen3technicalreport,
  title={{Qwen3 Technical Report}},
  author={{Qwen Team}},
  year={2025},
  eprint={2505.09388},
  archivePrefix={arXiv},
  primaryClass={cs.CL},
  url={https://arxiv.org/abs/2505.09388}
}

@misc{zhou2023ifeval,
  title={Instruction-Following Evaluation for Large Language Models},
  author={Zhou, Jeffrey and Lu, Tianjian and Mishra, Swaroop and Brahma, Siddhartha and Basu, Sujoy and Luan, Yi and Zhou, Denny and Hou, Le},
  year={2023},
  eprint={2311.07911},
  archivePrefix={arXiv},
  url={https://arxiv.org/abs/2311.07911}
}

@misc{skripko2025ifevalfc,
  title={Instruction-Following Evaluation in Function Calling for Large Language Models},
  author={Skripko, Nikolai},
  year={2025},
  eprint={2509.18420},
  archivePrefix={arXiv},
  url={https://arxiv.org/abs/2509.18420}
}

@article{bailey2026selfguidance,
  title={Scaling Self-Play with Self-Guidance},
  author={Bailey, Luke and Wen, Kaiyue and Dong, Kefan and Hashimoto, Tatsunori and Ma, Tengyu},
  journal={arXiv preprint arXiv:2604.20209},
  year={2026},
  url={https://arxiv.org/abs/2604.20209}
}

@article{pu2026survive,
  title={Survive or Collapse: The Asymmetric Roles of Data Gating and Reward Grounding in Self-Play RL},
  author={Pu, Sophia Xiao and Weng, Zhaotian and Liu, Chengzhi and Srinivasa, Jayanth and Liu, Gaowen and Wang, William Yang and Wang, Xin Eric},
  journal={arXiv preprint arXiv:2605.22217},
  year={2026},
  url={https://arxiv.org/abs/2605.22217}
}

@article{chen2026selfevolving,
  title={Are Self-Evolving Agents Continual Learners?},
  author={Chen, Xiaoyin and Huang, Yizheng and Xu, Yinglun and Zhao, Ziyun and McQuinn, Emmett and Liu, Julie and Yao, Hope},
  journal={arXiv preprint arXiv:2610.25858},
  year={2026},
  url={https://arxiv.org/abs/2610.25858}
}

@misc{he2025deepmath,
  title={{DeepMath-103K}: A Large-Scale, Challenging, Decontaminated, and Verifiable Mathematical Dataset for Advancing Reasoning},
  author={He, Zhiwei and Liang, Tian and Xu, Jiahao and Liu, Qiuzhi and Chen, Xingyu and Wang, Yue and Song, Linfeng and Yu, Dian and Liang, Zhenwen and Wang, Wenxuan and Zhang, Zhuosheng and Wang, Rui and Tu, Zhaopeng and Mi, Haitao and Yu, Dong},
  year={2025},
  eprint={2504.11456},
  archivePrefix={arXiv},
  url={https://arxiv.org/abs/2504.11456}
}

@misc{bai2022constitutional,
  title={Constitutional {AI}: Harmlessness from {AI} Feedback},
  author={Bai, Yuntao and Kadavath, Saurav and Kundu, Sandipan and others},
  year={2022},
  eprint={2212.08073},
  archivePrefix={arXiv},
  url={https://arxiv.org/abs/2212.08073}
}

@inproceedings{sun2023selfalign,
  title={Principle-Driven Self-Alignment of Language Models from Scratch with Minimal Human Supervision},
  author={Sun, Zhiqing and Shen, Yikang and Zhou, Qinhong and Zhang, Hongxin and Chen, Zhenfang and Cox, David and Yang, Yiming and Gan, Chuang},
  booktitle={Advances in Neural Information Processing Systems},
  year={2023},
  url={https://arxiv.org/abs/2305.03047}
}

@misc{guan2024deliberative,
  title={Deliberative Alignment: Reasoning Enables Safer Language Models},
  author={Guan, Melody Y. and Joglekar, Manas and Wallace, Eric and Jain, Saachi and Barak, Boaz and Helyar, Alec and Dias, Rachel and Vallone, Andrea and Ren, Hongyu and Wei, Jason and Chung, Hyung Won and Toyer, Sam and Heidecke, Johannes and Beutel, Alex and Glaese, Amelia},
  year={2024},
  eprint={2412.16339},
  archivePrefix={arXiv},
  url={https://arxiv.org/abs/2412.16339}
}
\bibliographystyle{plainnat}

\clearpage
\appendix
\noindent{\sffamily\bfseries\color{fidelityteal}\large APPENDIX}\par\vspace{0.8em}
\section{Cases of Regression During Self-Play}
\label{app:regression_cases}

Table~\ref{tab:regression_cases} compares the initial model and Skill Self-Play after five rounds on ZebraLogic \citep{lin2025zebralogic}, with eight responses per puzzle at temperature~1.

\begin{table}[!htbp]
\caption{Selected ZebraLogic regressions in self-play without retention. Entries count correct grids out of eight responses. Puzzle IDs identify the corresponding benchmark instances. }
\label{tab:regression_cases}
\centering\tablestyle
\begin{tabular*}{\linewidth}{@{\extracolsep{\fill}}llccP{0.52\linewidth}@{}}
\toprule
\textbf{Task} & \textbf{Instance} & \textbf{Base} & \textbf{\shortstack{Skill\\Self-Play}} & \textbf{Observed failure} \\
\midrule
ZebraLogic & \texttt{4x6-6} & 5/8 & 0/8 & Completed grids assign attributes to the wrong houses and violate ordering clues. \\
\addlinespace[3pt]
ZebraLogic & \texttt{3x3-36} & 8/8 & 4/8 & One completed grid places two people in adjacent houses when a clue requires a house between them. \\
\bottomrule
\end{tabular*}
\end{table}

On \texttt{4x6-6}, all five complete grids produced after five rounds violate at least two of fourteen clues. One separates the blonde-haired person from the Swede despite a same-house clue and places white to the right of the Norwegian despite a directly-left constraint. Its reasoning also conflates hair color with color preference. On \texttt{3x3-36}, one wrong grid places Meredith and Fred adjacent, violating the intervening-house clue while satisfying the other four. Exhaustive enumeration confirms a unique solution; the other three failed responses do not pass the benchmark's output-structure checks.

These failures occur while overall accuracy rises from $46.86\%$ to $62.66\%$. We verify each violation against the puzzle clues, excluding differences caused solely by alternative spellings of labels.

\section{Additional Constraint-Fidelity Evidence}
\label{app:retention_details}

\FloatBarrier
\subsection{ZebraLogic Case Comparisons}

Table~\ref{tab:learning_retention} compares final-model performance on the two cases above.

\begin{table}[!htbp]
\captionsetup{width=0.76\linewidth}
\caption{\textbf{Gemma ZebraLogic accuracy and case comparisons after five rounds.} Overall accuracy uses avg@8 with sampling SD. Individual cases report correct grids out of eight.}
\label{tab:learning_retention}
\centering\tablestyle
\begin{tabular*}{0.76\linewidth}{@{\extracolsep{\fill}}lrr@{}}
\toprule
\textbf{Measure} & \textbf{Skill Self-Play} & \textbf{RGSP} \\
\midrule
Complete-grid accuracy $\uparrow$ & $62.66\pm 0.79$\% & $63.78\pm 0.88$\% \\
Instance \texttt{4x6-6} & 0/8 & 3/8 \\
Instance \texttt{3x3-36} & 4/8 & 7/8 \\
\bottomrule
\end{tabular*}
\end{table}

\FloatBarrier
\subsection{ZebraLogic Constraint Evaluation}
\label{app:zebra_fidelity_protocol}

\paragraph{Benchmark constraint evaluation.}
This analysis uses the same 1,000 test puzzles and model responses as Table~\ref{tab:zebra_results}. We select puzzles that Base solves correctly in all eight responses, using the benchmark's complete-grid score before inspecting either trained system. The clue checker verifies fixed positions, same-house relations, relative order, adjacency, and distances when the entities can be resolved. It covers 7,090 of 10,388 clues across 988 puzzles; all retained checks agree with the reference grids. Each response is counted once if it violates at least one checked clue. An intact final solution can be assessed even when the surrounding reasoning field makes the full JSON invalid.

Among these 194 puzzles, Skill Self-Play violates checked clues in four responses from four puzzles; RGSP does so on one response from a different puzzle. Inspection of the final grids confirms each violation against the corresponding clue. For example, \texttt{3x3-36} places Meredith and Fred in adjacent houses under self-play despite an intervening-house requirement, whereas \texttt{2x3-23} places grilled cheese and Fred in the same house under RGSP despite a directly-left requirement. Across the 1,552 responses per system, benchmark failures number 16 for Skill Self-Play and 14 for RGSP, giving complete-grid accuracies of $98.97\pm0.55\%$ and $99.10\pm0.77\%$ (mean $\pm$ sampling SD). Base accuracy is $100.00\pm0.00\%$ by subset construction. The clue checks identify which incorrect responses explicitly contradict a puzzle requirement.

\paragraph{Qwen test-set scoring.}
\label{app:qwen_zebra_fidelity}
We evaluate the final Qwen models on all 1,000 ZebraLogic test puzzles, with eight responses per puzzle, using the evaluation records underlying the main results. Protocol requires a valid JSON object with exactly the \texttt{reasoning} and \texttt{solution} fields, a string reasoning field, the required houses and attributes, and no duplicate keys. Grounding checks the recoverable final grid against executable clue predicates: a response fails if any checked clue is false, passes if every implemented check is evaluable and true, and is unresolved otherwise. These predicates cover a subset of the puzzle clues. Representation checks string-valued cells and the exact per-attribute value multisets in a complete grid.

Table~\ref{tab:qwen_zebra_fidelity} aligns question identifiers and sample indices and retains positions assessable for both models. Grounding failures number 569 versus 428 among 6,915 common positions; Representation failures number 1,046 versus 1,035 among 7,312. Protocol failures number 661 versus 479 among all 8,000 responses.

\FloatBarrier
\subsection{Qwen Mathematics by Difficulty and Subject}
\label{app:qwen_math_breakdown}

Tables~\ref{tab:qwen_deepmath_breakdown} and~\ref{tab:qwen_math_subjects} compare the final Qwen models on the same evaluation problems, grouped by difficulty and subject.

\begin{table}[!htbp]
\caption{Qwen DeepMath by difficulty and topic (accuracy in \%, avg@8). Values are mean $\pm$ sampling SD, defined as in Table~\ref{tab:math_results}; $\Delta$ is RGSP minus self-play in percentage points.}
\label{tab:qwen_deepmath_breakdown}
\centering\tablestyle
\begin{tabular*}{\textwidth}{@{\extracolsep{\fill}}lrrrrrr@{}}
\toprule
\textbf{Group} & \textbf{Tasks} & \textbf{Responses} & \textbf{Base} & \textbf{Skill Self-Play} & \textbf{RGSP} & \textbf{$\Delta$} \\
\midrule
\multicolumn{7}{l}{\textit{By difficulty}} \\
7.0 & 41 & 328 & 82.32\std{6.08} & 85.06\std{4.41} & 84.15\std{2.92} & -0.91 \\
7.5 & 33 & 264 & 80.68\std{3.95} & 78.79\std{4.58} & 83.33\std{3.62} & +4.55 \\
8.0 & 43 & 344 & 86.92\std{2.76} & 88.37\std{4.31} & 86.63\std{4.26} & -1.74 \\
8.5 & 11 & 88 & 81.82\std{13.74} & 84.09\std{9.41} & 85.23\std{9.64} & +1.14 \\
\midrule
\multicolumn{7}{l}{\textit{By topic}} \\
Algebra & 38 & 304 & 91.78\std{4.09} & 91.45\std{2.72} & 88.16\std{4.87} & -3.29 \\
Applied Mathematics & 11 & 88 & 87.50\std{4.70} & 87.50\std{9.64} & 89.77\std{5.83} & +2.27 \\
Calculus & 37 & 296 & 78.72\std{4.89} & 78.38\std{4.57} & 79.73\std{4.79} & +1.35 \\
Differential Equations & 1 & 8 & 100.00\std{0.00} & 100.00\std{0.00} & 100.00\std{0.00} & +0.00 \\
Discrete Mathematics & 12 & 96 & 72.92\std{7.39} & 71.88\std{9.90} & 76.04\std{6.95} & +4.17 \\
Geometry & 4 & 32 & 84.38\std{12.94} & 90.62\std{12.94} & 100.00\std{0.00} & +9.38 \\
Number Theory & 8 & 64 & 54.69\std{17.60} & 68.75\std{13.36} & 73.44\std{15.58} & +4.69 \\
Other & 7 & 56 & 91.07\std{13.09} & 96.43\std{6.61} & 94.64\std{7.39} & -1.79 \\
Precalculus & 10 & 80 & 92.50\std{4.63} & 92.50\std{8.86} & 91.25\std{6.41} & -1.25 \\
\midrule
Overall & 128 & 1,024 & 83.40\std{2.95} & 84.47\std{2.30} & 84.86\std{2.50} & +0.39 \\
\bottomrule
\end{tabular*}
\end{table}

RGSP produces four more correct responses overall, with gains varying across difficulty levels and topics.

\begin{table}[!htbp]
\caption{Qwen MATH by subject (accuracy in \%, avg@8). Values are mean $\pm$ sampling SD, defined as in Table~\ref{tab:math_results}; $\Delta$ is RGSP minus self-play in percentage points.}
\label{tab:qwen_math_subjects}
\centering\tablestyle
\begin{tabular*}{\textwidth}{@{\extracolsep{\fill}}lrrrrrr@{}}
\toprule
\textbf{Group} & \textbf{Tasks} & \textbf{Responses} & \textbf{Base} & \textbf{Skill Self-Play} & \textbf{RGSP} & \textbf{$\Delta$} \\
\midrule
Algebra & 145 & 1,160 & 99.22\std{0.68} & 99.40\std{0.78} & 99.48\std{0.49} & +0.09 \\
Counting \& Probability & 53 & 424 & 97.64\std{1.33} & 97.41\std{1.40} & 96.70\std{1.67} & -0.71 \\
Geometry & 39 & 312 & 96.47\std{1.91} & 96.47\std{1.33} & 96.79\std{1.19} & +0.32 \\
Intermediate Algebra & 60 & 480 & 98.96\std{1.53} & 99.38\std{0.86} & 99.17\std{1.26} & -0.21 \\
Number Theory & 39 & 312 & 94.87\std{1.94} & 96.15\std{1.37} & 96.15\std{1.37} & +0.00 \\
Prealgebra & 113 & 904 & 97.35\std{0.95} & 97.35\std{0.47} & 97.46\std{0.88} & +0.11 \\
Precalculus & 63 & 504 & 93.65\std{1.20} & 93.85\std{1.02} & 94.64\std{1.18} & +0.79 \\
\midrule
Overall & 512 & 4,096 & 97.39\std{0.36} & 97.58\std{0.49} & 97.66\std{0.39} & +0.07 \\
\bottomrule
\end{tabular*}
\end{table}

\FloatBarrier
\subsection{DeepMath by Difficulty and Topic}
\label{app:deepmath_breakdown}

Table~\ref{tab:gemma_deepmath_breakdown} groups the same 128 Gemma evaluation tasks by the dataset's difficulty labels and top-level mathematical topics. Each task has eight responses; overall accuracy weights groups by size.

\begin{table}[!htbp]
\caption{Gemma DeepMath by difficulty and topic (accuracy in \%, avg@8). Values are mean $\pm$ sampling SD, defined as in Table~\ref{tab:math_results}; $\Delta$ is RGSP minus self-play in percentage points.}
\label{tab:gemma_deepmath_breakdown}
\centering\tablestyle
\begin{tabular*}{\textwidth}{@{\extracolsep{\fill}}lrrrrrr@{}}
\toprule
\textbf{Group} & \textbf{Tasks} & \textbf{Responses} & \textbf{Base} & \textbf{Skill Self-Play} & \textbf{RGSP} & \textbf{$\Delta$} \\
\midrule
\multicolumn{7}{l}{\textit{By difficulty}} \\
7.0 & 41 & 328 & 46.34\std{7.37} & 84.15\std{3.45} & 83.54\std{2.84} & -0.61 \\
7.5 & 33 & 264 & 45.83\std{8.33} & 81.06\std{6.22} & 84.09\std{4.21} & +3.03 \\
8.0 & 43 & 344 & 46.80\std{6.86} & 79.36\std{4.38} & 84.88\std{2.49} & +5.52 \\
8.5 & 11 & 88 & 51.14\std{18.78} & 86.36\std{8.42} & 82.95\std{7.59} & -3.41 \\
\midrule
\multicolumn{7}{l}{\textit{By topic}} \\
Algebra & 38 & 304 & 46.38\std{8.78} & 88.82\std{3.07} & 93.42\std{3.15} & +4.61 \\
Applied Mathematics & 11 & 88 & 46.59\std{16.43} & 77.27\std{4.86} & 81.82\std{4.86} & +4.55 \\
Calculus & 37 & 296 & 43.92\std{10.09} & 78.04\std{5.09} & 79.39\std{2.48} & +1.35 \\
Differential Equations & 1 & 8 & 50.00\std{53.45} & 100.00\std{0.00} & 100.00\std{0.00} & +0.00 \\
Discrete Mathematics & 12 & 96 & 42.71\std{5.34} & 67.71\std{9.38} & 68.75\std{7.39} & +1.04 \\
Geometry & 4 & 32 & 65.62\std{22.90} & 100.00\std{0.00} & 93.75\std{11.57} & -6.25 \\
Number Theory & 8 & 64 & 40.62\std{23.86} & 59.38\std{8.84} & 54.69\std{6.47} & -4.69 \\
Other & 7 & 56 & 51.79\std{21.51} & 87.50\std{9.16} & 96.43\std{6.61} & +8.93 \\
Precalculus & 10 & 80 & 57.50\std{18.32} & 97.50\std{4.63} & 96.25\std{5.18} & -1.25 \\
\midrule
Overall & 128 & 1,024 & 46.78\std{6.07} & 81.93\std{2.38} & 84.08\std{1.10} & +2.15 \\
\bottomrule
\end{tabular*}
\end{table}

RGSP produces 22 more correct responses overall. Its largest gains are at difficulty 8.0 and in algebra.

\FloatBarrier
\subsection{ZebraLogic by Puzzle Size}
\label{app:zebra_breakdown}

Table~\ref{tab:zebra_breakdown} partitions the same 1,000 puzzles into 25 sizes $H\times A$ (houses $\times$ attributes), each with 40 puzzles and 320 responses. Scores use the original complete-grid evaluator. For each backbone, we compare Base, Skill Self-Play, and RGSP on every size group.

\begin{table}[!htbp]
\caption{ZebraLogic complete-grid accuracy by puzzle size (\%, avg@8). Values are mean $\pm$ sampling SD. Each row has 40 puzzles and 320 responses per system. Size groups puzzles by their numbers of houses and attributes.}
\label{tab:zebra_breakdown}
\centering\tablestyle\setlength{\tabcolsep}{3pt}\renewcommand{\arraystretch}{1.08}
\begin{tabular*}{\textwidth}{@{\extracolsep{\fill}}lrrrrrrr@{}}
\toprule
 & & \multicolumn{3}{c}{Qwen} & \multicolumn{3}{c}{Gemma} \\
\cmidrule(lr){3-5}\cmidrule(l){6-8}
\textbf{Size} & \textbf{Tasks} & \textbf{Base} & \textbf{\shortstack{Skill\\Self-Play}} & \textbf{RGSP} & \textbf{Base} & \textbf{\shortstack{Skill\\Self-Play}} & \textbf{RGSP} \\
\midrule
$2\times 2$ & 40 & 100.00\std{0.00} & 100.00\std{0.00} & 100.00\std{0.00} & 99.06\std{1.29} & 99.38\std{1.16} & 100.00\std{0.00} \\
$2\times 3$ & 40 & 99.38\std{1.16} & 99.69\std{0.88} & 100.00\std{0.00} & 95.62\std{3.95} & 99.38\std{1.16} & 98.44\std{1.86} \\
$2\times 4$ & 40 & 96.25\std{2.31} & 99.38\std{1.16} & 98.75\std{1.34} & 93.44\std{3.99} & 99.06\std{1.29} & 99.69\std{0.88} \\
$2\times 5$ & 40 & 97.81\std{3.12} & 99.38\std{1.16} & 99.69\std{0.88} & 88.44\std{5.97} & 96.56\std{1.29} & 96.88\std{2.59} \\
$2\times 6$ & 40 & 94.69\std{2.48} & 95.62\std{1.77} & 96.56\std{1.86} & 80.62\std{2.91} & 94.06\std{1.86} & 91.88\std{2.22} \\
\midrule
$3\times 2$ & 40 & 97.19\std{1.60} & 97.19\std{1.60} & 97.50\std{0.00} & 94.69\std{2.81} & 98.44\std{1.86} & 100.00\std{0.00} \\
$3\times 3$ & 40 & 95.31\std{2.81} & 96.56\std{1.86} & 97.81\std{1.60} & 81.88\std{3.20} & 93.75\std{2.67} & 95.00\std{1.89} \\
$3\times 4$ & 40 & 94.06\std{2.29} & 94.38\std{2.91} & 95.94\std{1.86} & 73.44\std{4.62} & 91.25\std{3.78} & 89.06\std{2.65} \\
$3\times 5$ & 40 & 92.19\std{2.48} & 95.94\std{2.65} & 93.12\std{2.59} & 55.94\std{6.11} & 83.44\std{4.81} & 85.31\std{7.49} \\
$3\times 6$ & 40 & 75.00\std{2.99} & 85.31\std{2.48} & 85.31\std{4.52} & 43.44\std{8.76} & 74.38\std{3.95} & 79.06\std{5.33} \\
\midrule
$4\times 2$ & 40 & 97.81\std{2.48} & 96.88\std{2.91} & 98.12\std{1.16} & 80.62\std{4.58} & 95.00\std{2.31} & 95.31\std{2.48} \\
$4\times 3$ & 40 & 95.62\std{1.77} & 97.81\std{2.81} & 97.50\std{1.34} & 57.81\std{10.30} & 83.12\std{7.29} & 79.06\std{7.31} \\
$4\times 4$ & 40 & 81.88\std{3.95} & 86.56\std{6.11} & 91.56\std{2.65} & 34.38\std{6.51} & 66.88\std{9.04} & 69.38\std{6.23} \\
$4\times 5$ & 40 & 72.19\std{6.47} & 75.62\std{3.95} & 81.25\std{4.43} & 22.50\std{3.78} & 49.06\std{4.62} & 50.31\std{4.32} \\
$4\times 6$ & 40 & 47.50\std{6.68} & 56.56\std{7.90} & 63.44\std{4.99} & 9.38\std{2.59} & 24.69\std{4.52} & 27.50\std{6.12} \\
\midrule
$5\times 2$ & 40 & 96.56\std{1.29} & 96.25\std{2.99} & 95.31\std{2.09} & 55.00\std{5.35} & 81.56\std{3.76} & 84.38\std{4.58} \\
$5\times 3$ & 40 & 72.19\std{6.33} & 77.19\std{1.60} & 77.19\std{2.48} & 28.12\std{7.99} & 52.81\std{6.33} & 54.06\std{4.21} \\
$5\times 4$ & 40 & 66.88\std{4.77} & 74.06\std{6.26} & 79.06\std{5.82} & 14.69\std{3.88} & 34.06\std{3.52} & 36.88\std{8.63} \\
$5\times 5$ & 40 & 39.69\std{8.39} & 45.00\std{8.13} & 56.56\std{7.43} & 4.38\std{2.22} & 17.50\std{4.82} & 18.44\std{7.31} \\
$5\times 6$ & 40 & 20.62\std{5.63} & 30.00\std{7.56} & 42.19\std{4.90} & 0.94\std{1.29} & 9.06\std{3.99} & 11.25\std{5.00} \\
\midrule
$6\times 2$ & 40 & 88.44\std{5.16} & 93.75\std{2.99} & 93.44\std{3.52} & 39.38\std{8.53} & 72.50\std{6.81} & 72.19\std{7.49} \\
$6\times 3$ & 40 & 65.62\std{6.37} & 69.69\std{8.28} & 75.62\std{3.95} & 12.50\std{6.27} & 32.50\std{7.68} & 38.44\std{8.55} \\
$6\times 4$ & 40 & 31.25\std{5.18} & 37.19\std{6.74} & 46.25\std{6.12} & 5.31\std{2.81} & 15.00\std{4.23} & 17.50\std{6.68} \\
$6\times 5$ & 40 & 14.69\std{6.61} & 17.50\std{4.43} & 21.25\std{4.82} & 0.00\std{0.00} & 2.50\std{1.89} & 4.06\std{1.29} \\
$6\times 6$ & 40 & 5.31\std{3.39} & 5.31\std{4.11} & 10.62\std{3.72} & 0.00\std{0.00} & 0.62\std{1.16} & 0.31\std{0.88} \\
\midrule
Overall & 1,000 & 73.53\std{1.13} & 76.91\std{0.84} & 79.76\std{0.61} & 46.86\std{1.10} & 62.66\std{0.79} & 63.78\std{0.88} \\
\bottomrule
\end{tabular*}
\end{table}

\section{Projection Derivation and Experimental Details}
\label{app:projection_details}

\FloatBarrier
\subsection{From the Loss Objective to a Local Update}

At update $t$, estimate the retention constraint in Eq.~\eqref{eq:static_preservation} on sampled references from $\mathcal B_r$, with $\bar\theta=\theta_t$. Write $g=g_t$ and $h=h_t$ for the sampled learning and retention gradients. For the sampled retention loss $\widehat{\mathcal L}_{\mathrm{retain}}$ with locally Lipschitz gradient,
\begin{equation}
\widehat{\mathcal L}_{\mathrm{retain}}(\theta_t-\eta d)
=\widehat{\mathcal L}_{\mathrm{retain}}(\theta_t)
-\eta h^\top d+O(\eta^2\|d\|^2).
\label{eq:fidelity_linearization}
\end{equation}
Thus $h^\top d\geq0$ makes the first-order loss change nonpositive. Linearizing both losses and adding a quadratic proximity term gives
\begin{equation}
\min_{\Delta}\quad g^\top\Delta+\frac{\|\Delta\|^2}{2\eta}
\quad\text{subject to}\quad h^\top\Delta\leq0.
\label{eq:local_preservation}
\end{equation}
Substituting $\Delta=-\eta d$ rewrites the objective as $\frac{\eta}{2}\|d-g\|^2-\frac{\eta}{2}\|g\|^2$. Dropping the constant and positive scale yields
\begin{equation}
 d^*=\arg\min_d\frac12\|d-g\|_2^2
 \quad\text{subject to}\quad h^\top d\geq0.
\label{eq:projection_problem}
\end{equation}

\FloatBarrier
\subsection{Half-Space Projection}

If $h^\top g\geq0$, $g$ is feasible and minimizes Eq.~\eqref{eq:projection_problem}. Otherwise, the Lagrangian is
\begin{equation}
\mathcal J(d,\lambda)=\tfrac12\|d-g\|_2^2-\lambda h^\top d,
\qquad \lambda\geq0.
\end{equation}
Stationarity gives $d=g+\lambda h$. The active constraint $h^\top d=0$ then gives $\lambda=-h^\top g/\|h\|_2^2$. Hence the unique solution is
\begin{equation}
 d^*=\begin{cases}
 g-\dfrac{g^\top h}{\|h\|_2^2}h,&g^\top h<0,\\[6pt]
 g,&\text{otherwise}.
 \end{cases}
\label{eq:projection}
\end{equation}
When $h=0$, all directions are feasible and $d^*=g$. This is the A-GEM half-space projection \citep{chaudhry2019agem}, written in multiplier form in Eq.~\eqref{eq:dynamic_multiplier}. It removes the conflicting component along $h$ while leaving orthogonal components unchanged.

\FloatBarrier
\subsection{Published Reference Models}
\label{app:reference_models}

Table~\ref{tab:external_api} reports GPT-3.5 and GPT-4 results from the original API-Bank paper under its zero-shot protocol.

\begin{table}[ht]
\centering
\captionsetup{width=0.88\linewidth}
\caption{Published API-Bank reference results (correctness, \%). Values are from Table~3 of \citet{li2023apibank}, using its zero-shot evaluation protocol. Columns follow the ability categories in the source study.}
\label{tab:external_api}
\tablestyle
\begin{tabular*}{0.88\linewidth}{@{\extracolsep{\fill}}lrrrr@{}}
\toprule
\textbf{Model} & \textbf{Call} & \textbf{Retrieve+Call} & \textbf{Plan+Retrieve+Call} & \textbf{Total} \\
\midrule
GPT-3.5-turbo-0613 & 59.40 & 38.52 & 22.00 & 47.16 \\
GPT-4-0613 & 63.66 & 37.04 & 70.00 & 60.24 \\
\bottomrule
\end{tabular*}
\end{table}

\FloatBarrier
\subsection{Training Configurations}
\label{app:recorded_configs}

Skill Self-Play uses the full batch for main-task learning, replacing RGSP's retention examples with additional main-task groups. Shared settings and allocations appear in Appendix~\ref{app:aligned_protocol}. Both methods use correctness reward and KL coefficient 0.01.

All configurations use five rounds. API-Bank uses five Questioner and fifteen Solver updates per round; ZebraLogic uses three and ten, with a Solver response cap of 12,288 tokens. Table~\ref{tab:solver_updates} summarizes Solver update counts for the mathematical experiments and reference-bank comparison. All use a zero-warmup learning rate of $10^{-6}$. Each mathematical main-task group contains five sampled responses. Within each backbone, the Questioner update count and batch size are shared by RGSP and the baseline.

\begin{table}[!htbp]
\captionsetup{width=0.88\linewidth}
\caption{Solver updates for the mathematics and reference-bank experiments.}
\label{tab:solver_updates}
\centering\tablestyle
\begin{tabular*}{0.88\linewidth}{@{\extracolsep{\fill}}llrr@{}}
\toprule
\textbf{Experiment} & \textbf{Method} & \textbf{Updates per round} & \textbf{Total} \\
\midrule
Qwen mathematics & Skill Self-Play & 10 & 50 \\
Qwen mathematics & RGSP & 10 & 50 \\
\addlinespace[3pt]
Gemma mathematics & Skill Self-Play & 10 & 50 \\
Gemma mathematics & RGSP & 10 & 50 \\
\addlinespace[3pt]
Gemma ZebraLogic & Fixed bank & 10 & 50 \\
Gemma ZebraLogic & Dynamic bank & 10 & 50 \\
\bottomrule
\end{tabular*}
\end{table}

\FloatBarrier
\subsection{Evaluation Details}
\label{app:evaluation_details}

Within each domain, all methods use the same held-out test problems. Aggregate scores are computed from per-problem correctness. API-Bank has 399 Level 1 items, 67 Level 2 items, and 131 Level 3 items. MATH and DeepMath use fixed evaluation sets of 512 and 128 problems, respectively.

ZebraLogic's main results use the original complete-grid scorer. A separate scoring check normalizes case and alphanumeric punctuation, with month aliases for birthday attributes. Under this normalization rule, correct responses decrease relative to Base on 34 puzzles after Skill Self-Play and 29 after RGSP. These counts use eight samples per puzzle; the main tables retain the original scorer. Selected reasoning regressions are additionally checked against the puzzle clues to distinguish invalid grids from label mismatches.

\section{Retention Data and Training Settings}
\label{app:retention_settings}

Representative reference-generation and Solver prompt templates appear in Appendix~\ref{app:prompts}.

\FloatBarrier
\subsection{What Is Generated and What Is Retained}

The bank $\mathcal B_r$ contains task--target pairs $(x,y^\star)$ for teacher-forced NLL. Reference admission uses the current Solver before its training updates in that round. Candidates must pass task-specific validation and be solved correctly by the current Solver to enter the bank. For API-Bank and ZebraLogic, the NLL target is the verified Questioner answer in the required output format. For mathematics, it is the validated response from the current Solver.

Table~\ref{tab:retention_settings} summarizes Gemma; Appendix~\ref{app:qwen_settings} gives Qwen settings. All banks are maintained across rounds.

\begin{table}[!htbp]
\caption{Retention settings for Gemma. Batch entries count retention groups per Solver update. All three domains use raw-gradient projection.}
\label{tab:retention_settings}
\centering\tablestyle
\begin{tabular}{@{}P{0.16\linewidth}P{0.25\linewidth}P{0.25\linewidth}P{\dimexpr0.34\linewidth-6\tabcolsep\relax}@{}}
\toprule
\textbf{Setting} & \textbf{API-Bank} & \textbf{ZebraLogic} & \textbf{Mathematics} \\
\midrule
Task source & Current round's Questioner & Current round's Questioner & Current round's Questioner \\
\addlinespace[2pt]
Bank capacity & 256 & 256 & 320 \\
\addlinespace[2pt]
Target sequence & Verified canonical tool call & Verified canonical grid & Validated current-Solver response \\
\addlinespace[2pt]
New-entry check & Exact typed call under greedy decoding & Exact grid under greedy decoding & Exact mathematical and property checks on response from the current Solver \\
\addlinespace[2pt]
Refresh & Up to 63 replacements per round & 25\% per family & Up to 16 replacements per family per round \\
\addlinespace[2pt]
Retention batch & 16 & 16 & 8, independent dataloader \\
\addlinespace[2pt]
Update rule & Raw-gradient projection & Raw-gradient projection & Raw-gradient projection \\
\bottomrule
\end{tabular}
\end{table}

\FloatBarrier
\subsection{API-Bank: Verified Calls and Round-Wise Maintenance}

\paragraph{Generation and validation.}
The Questioner generates a synthetic tool specification, request, observation, and answer. Validation checks schema, operation uniqueness, required arguments, scalar types, and agreement between argument values and the request or specified observation fields. Candidates needing answer correction are rejected; prompts request fresh synthetic content.

Three prescribed families guide generation: Protocol enforces the interface and omission of unrequested optional arguments; Grounding binds arguments to observations amid distractors; Representation preserves strings such as \texttt{03} and \texttt{false} without converting them to numbers or booleans. The Questioner supplies instances within these families.

\paragraph{Admission and refresh.}
Previously admitted examples that the current Solver now fails receive priority when selecting entries to retain.

\paragraph{Target and sampling.}
The NLL target is the verified Questioner answer in canonical JSON within tool-call tags. Each update uses 16 retention groups within the 128-group actor batch; current-Solver responses determine admission.

\paragraph{Gemma avg@8 evaluation.}
Gemma API-Bank evaluation uses 597 test questions, temperature 1, eight responses per question, and an 8,192-token response cap. All three models receive the same questions and prompts and are evaluated against the same reference answers with the same scoring rules. For each model, inference divides the questions into two disjoint subsets, processes four questions per batch with 24 concurrent requests, and disables prefix caching. All 4,776 evaluated responses per model are complete and nonempty and are scored independently. Failed generation attempts are excluded.

\FloatBarrier
\subsection{ZebraLogic: Verified Synthetic Grids}

The Questioner authors both a hidden grid and the constraints describing it. A constraint-satisfaction checker tests validity and uniqueness, and rejects proposals if normalization would alter the supplied solution or constraints. Prompts render the checked constraints for the Solver. Generation instructions request small synthetic puzzles that test the three requirements: following the output schema, assigning values to the specified attributes and houses, and preserving labels exactly.

New entries must be solved exactly by the current Solver under greedy decoding. The bank uses the same family-balanced maintenance rule, with 25\% per-family refresh and priority for previously admitted examples that now fail. Benchmark and prompt identifiers from the current training tasks are excluded during admission. The NLL target is the canonical JSON object containing an empty \texttt{reasoning} field and the verified Questioner-generated \texttt{solution}. Each update uses 112 main groups and 16 retention groups, compared with 128 main groups for the no-retention baseline.

\paragraph{Reference maintenance in the full self-play loop.}
\label{app:zebra_refresh_runs}
The Gemma ZebraLogic retention controls share the initial model, Questioner, and first-round training tasks and references. In rounds 2--5, each Questioner receives three updates and generates curricula from its own Solver's feedback. The fixed-bank variant keeps its initial 256 references and targets throughout training. All controls use learning rate $10^{-6}$ and ten Solver updates per round (Table~\ref{tab:solver_updates}). Evaluation uses the same 1,000 ZebraLogic test puzzles with eight samples each.

\FloatBarrier
\subsection{Mathematics: Reference Banks and Raw Projection}

Both mathematical backbones use 64 references per family: solution validity, condition grounding, counting, exact representation, and existence/determinacy. Questioner tasks and answers undergo exact mathematical and property checks; new entries also require a correct response from the current Solver under greedy decoding. This validated response supplies the NLL target. Refresh and prompts appear in Appendices~\ref{app:fixed_refresh} and~\ref{app:math_property_prompts}.

Each Solver update uses 32 main groups with five sampled responses each and eight retention groups. Retention batches cover all five families plus three rotating slots. Reference sampling restarts when the bank is updated for a new round. Each round has one Questioner update with 64 prompts and four responses, followed by ten Solver updates. Main-task admission checks Questioner references against ten responses from the current Solver, accepting agreement rates from 0.25 to 0.75; generation stops after a completed wave supplies at least 32 accepted tasks per stream. Skill and exploration streams are mixed equally.

Skill Self-Play uses 40 main groups per update (Table~\ref{tab:aligned_protocol}).

\FloatBarrier
\subsection{Reference Admission}

Reference admission in API-Bank and ZebraLogic filters benchmark and current main-task prompt identifiers.

Banks remain fixed within a round; sampled reference gradients and projection decisions change at each Solver update.

\FloatBarrier
\subsection{API-Bank Retention Controls}
\label{app:api_retention_ablation}
The fixed-bank Qwen controls reuse the same 256 Questioner-generated references and targets throughout five rounds. The dynamic NLL control shares their initial bank, first-round Questioner, and 8,000 training tasks, starting its Solver from Base with a fresh optimizer. In rounds 2--5, its bank retains 193 entries and admits 63 new entries per round using the current Questioner and checks by the current Solver. Subsequent curricula follow each run's Solver feedback. Each round uses five Questioner and fifteen Solver updates; each Solver update allocates 112 main-task groups and 16 retention groups. The controls use correctness reward and a KL coefficient of 0.01. NLL addition uses $\mathcal L_{\mathrm{learn}}+0.5\mathcal L_{\mathrm{retain}}$ without projection; the projection controls use Eq.~\eqref{eq:dynamic_multiplier}. Evaluation covers 597 API-Bank test items with eight responses each, temperature 1, and an 8,192-token cap. The dynamic NLL control answers 2,853/4,776 responses correctly, compared with 2,848/4,776 for fixed-bank NLL. An additional fixed-bank NLL run with $\alpha=0.005$ reaches $57.66\pm0.56\%$; Skill Self-Play reaches $56.55\pm0.65\%$ as reported in Table~\ref{tab:main_results}.

\FloatBarrier
\subsection{Qwen Training and Evaluation Settings}
\label{app:qwen_settings}

\paragraph{Decoding.}
Qwen avg@8 evaluations use temperature 1 and eight responses per item. API-Bank uses an 8,192-token cap. Qwen ZebraLogic uses a configured response cap of 12,288 tokens for both Skill Self-Play and RGSP. Both methods start at 73.53\% accuracy. For each model, tables and curves use one selected set of eight responses per problem; MATH shares the initial-model evaluation across methods.

All Qwen experiments use Qwen3-4B-Instruct-2507. API-Bank uses five Questioner and fifteen Solver updates per round; ZebraLogic uses three and ten, with a task-generation refill limit of 256 and a 12,288-token train/evaluation cap. Both use five self-play rounds. RGSP uses 256-reference banks with the domain-specific admission and refresh rules above, correctness reward, KL coefficient 0.01, and raw-gradient projection. Skill Self-Play disables retention and projection.

Qwen mathematics follows the shared mathematical configuration above. Its first bank is generated by the first updated Questioner; subsequent Questioners receive feedback from the current Solver's responses to the previous bank.

Both mathematical systems use identical test problems and share the initial-model responses. The separate 117-item validity holdout scores 936/936 under avg@8 for Base and both final Qwen systems.

\FloatBarrier
\subsection{Round-Wise Mathematical Bank Maintenance}
\label{app:fixed_refresh}

After each Questioner update and before Solver training, the current Solver attempts the previous mathematical reference bank again. Within each family, the bank retains all references that the Solver now fails and at least 48 of the 64 old entries in total, then admits up to 16 validated new tasks. If too few eligible candidates are available, additional old entries fill the remaining slots. Retained entries keep their original targets. The bank therefore maintains 320 references, with at most 80 replacements per round.

The current Questioner receives property-specific failure counts and examples to guide generation. New references must pass mathematical and property validation as well as current-Solver admission. Each reference bank remains fixed during its round's ten Solver updates.

\FloatBarrier
\subsection{Shared Configuration and Batch Allocation}
\label{app:aligned_protocol}

Within each backbone and domain, Skill Self-Play and RGSP share initialization, training rounds, Questioner updates and batches, main-task rollout count, reward, KL coefficient, optimizer, learning-rate schedule, generation/admission rules, skill-library maintenance, response limits, and evaluation settings. Skill Self-Play disables retention data, NLL, and projection.

The baseline replaces the retention allocation with additional main-task groups. Let $G_{\mathrm{main}}$ denote the number of main-task groups and $B_{\mathrm{retain}}$ the number of reference examples used per update. The allocation satisfies
\begin{equation}
G_{\mathrm{main}}^{\mathrm{Skill\text{-}SP}}
=G_{\mathrm{main}}^{\mathrm{RGSP}}+B_{\mathrm{retain}}^{\mathrm{RGSP}}.
\end{equation}
Each main-task group supplies five sampled responses for GRPO, whereas a retention example supplies its reference target for NLL. The two methods therefore receive the same total number of task and reference inputs per update.

\begin{table}[!htbp]
\captionsetup{width=0.82\linewidth}
\caption{Per-update allocation for both Qwen and Gemma.}
\label{tab:aligned_protocol}
\centering\tablestyle
\begin{tabular*}{0.82\linewidth}{@{\extracolsep{\fill}}lrrr@{}}
\toprule
\textbf{Domain} & \textbf{\shortstack{Skill Self-Play\\main groups}} & \textbf{\shortstack{RGSP\\main groups}} & \textbf{\shortstack{RGSP\\retention examples}} \\
\midrule
API-Bank & 128 & 112 & 16 \\
ZebraLogic & 128 & 112 & 16 \\
Mathematics & 40 & 32 & 8 \\
\bottomrule
\end{tabular*}
\end{table}

Training schedules are given in Appendix~\ref{app:recorded_configs}. Both mathematical backbones use 64 Questioner prompts and learning rate $10^{-6}$ from the first update. All four benchmarks use avg@8.

\section{Prompt Templates for Reference Construction}
\label{app:prompts}

This appendix summarizes the reference-generation requirements and Solver instructions for each domain. Placeholders are filled with task-specific content. Both mathematical backbones use the construction below.

\FloatBarrier
\subsection{API-Bank References}
\paragraph{Questioner: Protocol requirement.}
\begin{quote}\small\ttfamily\raggedright
Give the target tool at least one optional parameter that is deliberately absent from the request and answer. Include required and optional fields; never invent defaults.
\end{quote}
\paragraph{Questioner: Grounding requirement.}
\begin{quote}\small\ttfamily\raggedright
Use a prior observation with at least two distinct IDs or tokens. Use a binding from a requested parameter to the correct observation key. Include a distractor observation value.
\end{quote}
\paragraph{Questioner: Representation requirement.}
\begin{quote}\small\ttfamily\raggedright
Use at least one required string parameter with a typed-looking literal such as "false", "03", "null", "3.0", or a string containing a quote or backslash. Preserve it as a JSON string.
\end{quote}
\paragraph{Solver: system instruction (template).}
\begin{quote}\small\ttfamily\raggedright
You are a tool-calling assistant. Make exactly one tool call. Follow the declared interface exactly, copy grounded values without invention, and preserve every declared representation.

Available Tools:
[rendered tool signatures and descriptions]

Output exactly one call in this format:
<tool\_call>
\{"name": "ToolName", "parameters": \{"parameter": "value"\}\}
</tool\_call>
\end{quote}
The user message supplies the operation, literal inputs, and any observation-key bindings. The validator checks the Questioner answer against these fields before it becomes a retention target.
\FloatBarrier
\subsection{ZebraLogic References}
\paragraph{Questioner: Protocol requirement.}
\begin{quote}\small\ttfamily\raggedright
Emphasize a complete one-to-one grid with the exact declared house and attribute schema.
\end{quote}
\paragraph{Questioner: Grounding requirement.}
\begin{quote}\small\ttfamily\raggedright
Use distinct, similar-looking synthetic names or identifiers; each value is an immutable reference.
\end{quote}
\paragraph{Questioner: Representation requirement.}
\begin{quote}\small\ttfamily\raggedright
Include a value from ["false",\allowbreak"true",\allowbreak"null",\allowbreak"03",\allowbreak"3.0",\allowbreak"+3",\allowbreak"-3",\allowbreak"1e3"] as a JSON STRING; preserve all labels literally.
\end{quote}
\paragraph{Solver: system instruction.}
\begin{quote}\small\ttfamily\raggedright
You solve logic-grid puzzles. Use every clue, assign each attribute value exactly once, and check the completed grid against all constraints. Return one valid JSON object with keys "reasoning" and "solution". Do not use Markdown code fences or put text outside the JSON object.
\end{quote}
The user message contains the rendered clues and the required output schema. The constraint solver verifies uniqueness and consistency of the proposed grid; the canonical verified solution supplies the NLL target.
\FloatBarrier
\subsection{Mathematical Constraint-Fidelity References}
\label{app:math_property_prompts}

The Questioner generates fresh parameters, calculations, and reference answers within predefined families and schemas, using shared and property-specific instructions. Protocol covers solution validity, counting, and existence/determinacy; Grounding covers condition grounding; Representation covers exact representation.

\paragraph{Questioner: Grounding requirement.}
\begin{quote}\small\ttfamily\raggedright
Use exactly the named variables, inclusive bounds, original domain and conditions. Respect the stated recurrence branch, the 1-based target\_index, and the declared minimum/maximum or aggregate. The reference must answer the REQUESTED target, not a correct value for another index, variable, extremum, or unconstrained problem. Use the supplied property-specific failure statistics to vary fresh parameters.
\end{quote}
The required answer formats differ: the Questioner supplies an unboxed answer-only \texttt{reference}; the Solver supplies a boxed final answer. To provide feedback, we probe the current Solver on the previous training reference bank and supply at most six failed examples per property, including the expected answers, relevant Solver output, and failed checks. Feedback uses training-bank examples exclusively. Recently selected tasks are included in the generation context to discourage duplicates. Counting tasks also vary the permitted parameter ranges.

\paragraph{Solver: system instruction.}
\begin{quote}\small\ttfamily\raggedright
Solve the original mathematical problem and follow its explicit answer contract. Use one final \textbackslash{}boxed\{...\}. Scalar answers must be canonical integers or reduced slash fractions. Complete solution sets must be ascending JSON integer lists.
\end{quote}

\paragraph{Validation and retention target.}
Validation checks mathematical correctness, requested solution-set completeness, target binding, and canonical answer representation. We reject invalid Questioner references and admit a task only when the current Solver produces a correct response under greedy decoding. The checks cover the final answer and required output format; the full validated response supplies the NLL target. Bank maintenance follows Appendix~\ref{app:fixed_refresh}. Property checks guide admission and feedback; training uses correctness reward.

\clearpage
\section{Ablation Trajectories}
\label{app:learning_curves}

\begin{figure}[htbp]
\centering
\includegraphics[width=\textwidth]{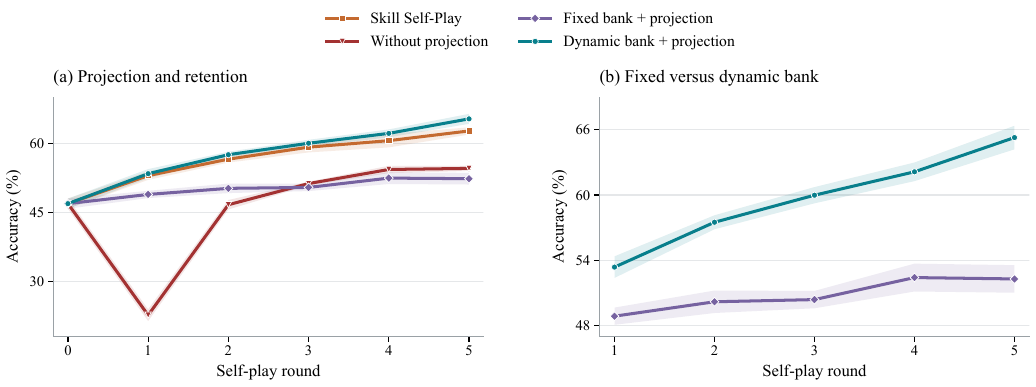}
\caption{\textbf{ZebraLogic ablation trajectories (Gemma, avg@8).} Left: Skill Self-Play and three retention variants before training and across five self-play rounds. Right: fixed-bank and dynamic-bank projection across five rounds. Retention variants use references generated without family quotas. Shading denotes $\pm$ one sampling SD. Dynamic-bank RGSP reaches 65.29\% after five rounds, versus 52.29\% for the fixed bank. Training settings appear in Appendix~\ref{app:zebra_refresh_runs}.}
\label{fig:ablation_curves}
\end{figure}

Figure~\ref{fig:ablation_curves} compares how bank maintenance and the update rule affect Gemma ZebraLogic accuracy across self-play rounds.

\end{document}